\documentclass{article}
\usepackage{arxiv}
\usepackage[utf8]{inputenc}
\usepackage[T1]{fontenc}
\usepackage{hyperref}
\usepackage{url}
\usepackage{booktabs}
\usepackage{multirow}
\usepackage{amsfonts}
\usepackage{amsmath}
\usepackage{amssymb}
\usepackage{amsthm}
\usepackage{nicefrac}
\usepackage{microtype}
\usepackage{graphicx}
\usepackage{xcolor}
\usepackage{tabularx}
\usepackage{bm}
\usepackage{adjustbox}

\newtheorem{theorem}{Theorem}
\newtheorem{proposition}{Proposition}
\theoremstyle{remark}
\newtheorem{remark}{Remark}

\title{Padong: Continuous-Time Wave Sequence Architecture for Asynchronous Trajectories and Oscillatory Systems}
\makeatletter
\@ifundefined{shorttitle}{%
  \chead{\@title}%
}{%
}
\makeatother

\author{
  Byunggu Yu\thanks{Corresponding author: \texttt{byu@udc.edu}. Code \& Benchmarks: \url{https://github.com/yumakemore/Padong}} \quad and \quad Justin Kim \\
  Department of Computer Science and Information Technology \\
  University of the District of Columbia \\
  Washington, D.C., USA \\
  \texttt{\{byu, junwhan.kim\}@udc.edu} \\
  \textbf{Code \& Benchmarks:} \url{https://github.com/yumakemore/Padong}
}

\begin{document}
\maketitle

\begin{abstract}
Real-world continuous trajectories and oscillatory signals unfold over asynchronous physical time, yet prevailing sequence architectures either assume a rigid discrete clock or incur heavy sequential latency from iterative numerical differential equation solvers. To attack these conceptual limitations, we introduce \textbf{Padong} (pronounced \textit{pah-dohng}), a specialized continuous-time wave sequence architecture designed for asynchronous trajectories and oscillatory systems without numerical ODE solvers \cite{yu2026dawin}. Within each layer, non-local damped wave interference (\texttt{PadongInterference}) propagates phase-resonant signals across arbitrary elapsed gaps $\Delta \tau_{ij} = \tau_i - \tau_j$, while consecutive associative wave integration (\texttt{DAWINLinear}) advances local quadrature states in $\mathcal{O}(\log L)$ parallel depth \cite{yu2026dawin}. Theoretically, we prove that standard rotary position embedding (\textbf{RoPE}) attention logits emerge identically as the frictionless, uniform-grid boundary limit ($\gamma_h \to 0^+$, $\tau_i = i$) of Stage~1 damped wave interference \cite{su2024roformer}. We further establish strict continuous-time causality across episode resets and prove boundedness of wave states and transported values under positive minimum sampling intervals. Across 12 parameter-matched benchmark tasks (10 seeds) evaluated against nine comparators and ablations---\textbf{Padong-Linear}, \textbf{Padong-Undamped}, \textbf{DAWIN-Transformer} \cite{yu2026dawin}, \textbf{Time-Transformer} \cite{yu2026dawin}, \textbf{RoPE-Transformer} \cite{su2024roformer}, \textbf{ContiFormer} \cite{chen2023contiformer}, \textbf{GRU-D} \cite{che2018recurrent}, \textbf{Mamba} \cite{gu2024mamba}, and \textbf{S5} \cite{smith2023simplified}---\textbf{Padong} achieves the lowest error among all evaluated architectures on real-world pedestrian motion forecasting ($0.1710$ ADE, $10/10$ seed wins over all 7 external comparators, $p < 0.001$) and out-of-range damped oscillator extrapolation ($0.4028$ NRMSE). Moreover, it preserves long-horizon ($L=512$) wave recall ($0.1378$--$0.1525$ NRMSE vs.\ $0.6719$--$1.0045$ for RoPE-Transformer, ContiFormer, GRU-D, and Mamba), exhibits strong sensitivity to temporal interval interventions ($+529.98\%$ error shift on $L=512$ wave recall vs.\ $+0.13\%$ on a $\Delta t$-irrelevant control), and accelerates $L=4{,}096$ forward inference by $2.98\times$ over ODE-based ContiFormer (with $66.6\%$ lower peak VRAM) and $9.43\times$--$30.04\times$ over reference PyTorch recurrences (GRU-D, S5, Mamba).
\end{abstract}


\section{Introduction}
\label{sec:intro}

In emerging spatiotemporal, autonomous, and clinical applications, continuous trajectories and oscillatory signals unfold over physical time with irregularly spaced timestamps $\tau_i$ separated by varying intervals $\Delta t_i = \tau_i - \tau_{i-1}$ \cite{yu2026dawin}. Although real-world physical and biological processes evolve continuously over time, computer systems can record their states only at discrete, asynchronous instants---this would otherwise require infinite computational speed and sensor resolution. Consequently, modeling the underlying continuous dynamics between observations remains a central challenge. Contemporary sequence paradigms divide sharply along how they handle time, suffering from two major conceptual limitations:
\begin{enumerate}
    \item \textit{Discrete-Grid Attention Invariance:} Standard attention architectures \cite{vaswani2017attention} assume a uniform discrete clock ($\tau_i = i$). Retrofitting them via rotary position embeddings (RoPE) \cite{su2024roformer}, raw interval concatenation (Time-Transformer) \cite{yu2026dawin}, or hybrid wave feed-forward layers (DAWIN-Transformer) \cite{yu2026dawin} still leaves non-local cross-event attention anchored to integer token offsets rather than physical elapsed gaps $\Delta \tau_{ij} = \tau_i - \tau_j$.
    \item \textit{Sequential Solver and Recurrence Bottlenecks:} Continuous-time differential equation models---such as Neural ODEs, Neural CDEs, and ContiFormer \cite{chen2018neural,kidger2020neural,chen2023contiformer}---evolve latent states across irregular intervals through numerical integration, incurring substantial sequential latency and discretization error. Similarly, exponential-decay recurrent networks (GRU-D) \cite{che2018recurrent} and diagonal or selective state-space models (S5, Mamba) \cite{gu2022efficiently,smith2023simplified,gu2024mamba} compress history strictly through step-by-step state transitions without direct non-local cross-event phase resonance.
\end{enumerate}

\begin{figure}[t]
  \centering
  \includegraphics[width=0.72\textwidth]{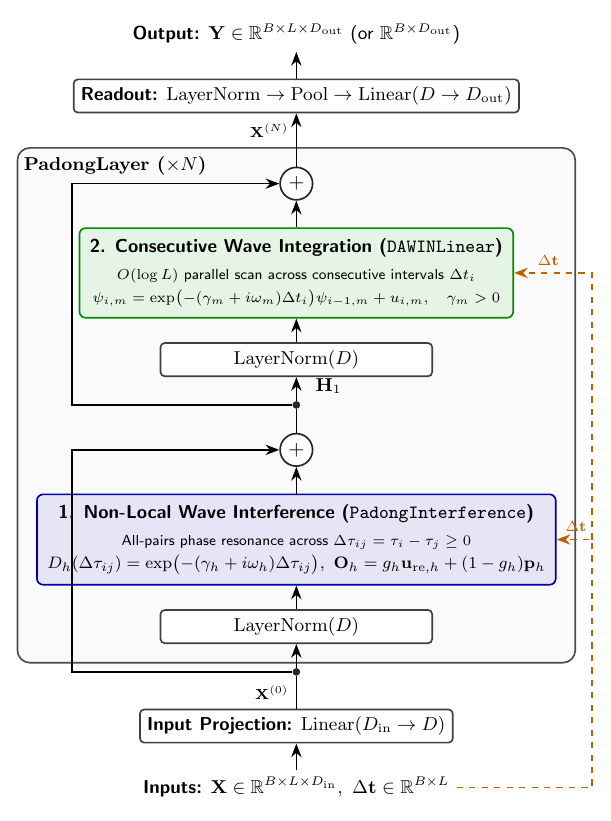}
  \caption{High-level overview of \textsc{Padong}. Each Pre-Norm block fuses non-local wave interference across $\Delta\tau_{ij} = \tau_i - \tau_j$ with consecutive associative wave integration across $\Delta t_i$.}
  \label{fig:padong_simple}
\end{figure}

To overcome both limitations simultaneously, we propose \textbf{Padong} (pronounced \textit{pah-dohng}), a continuous-time wave sequence architecture tailored to asynchronous trajectories and oscillatory systems. The guiding idea is to replace discrete index heuristics and iterative numerical ODE solvers with two complementary closed-form wave operators: each \textbf{Padong} block unifies non-local damped wave interference across arbitrary elapsed gaps $\Delta \tau_{ij}$ with consecutive associative wave integration across $\Delta t_i$ (Figure~\ref{fig:padong_simple}). Notably, we prove that standard rotary self-attention (RoPE) \cite{su2024roformer} is not an ad hoc positional trick, but emerges identically as the frictionless, uniform-grid boundary case ($\gamma_h \to 0^+$, $\tau_i = i$) of \textbf{Padong}'s damped wave interference operator.

\begin{table*}[t]
\centering
\footnotesize
\setlength{\tabcolsep}{4.5pt}
\caption{Structural comparison of evaluated sequence architectures and ablations.}
\label{tab:arch_comparison}
\resizebox{\textwidth}{!}{%
\begin{tabular}{llllcc}
\toprule
\textbf{Architecture} & \textbf{Non-Local} & \textbf{Consecutive} & \textbf{Cont.\ $\Delta t$} & \textbf{Solver-Free} & \textbf{RoPE Limit} \\
\midrule
RoPE-Transformer \cite{su2024roformer} & Discrete rotary attn & Pointwise FFN & No ($\tau_i = i$) & Yes & Exact \\
Time-Transformer \cite{yu2026dawin} & Discrete attn & Pointwise FFN & Input concat & Yes & No \\
ContiFormer \cite{chen2023contiformer} & ODE $Q/K/V$ & Pointwise FFN & Yes (ODE) & No & No \\
OsciFormer \cite{shende2026osciformer} & Driven oscillator modes & Pointwise FFN & Attention only & Yes & No \\
GRU-D \cite{che2018recurrent} & None & Decay GRU cell & Exp.\ decay & Yes & No \\
S5 \cite{smith2023simplified} & None & Diagonal ZOH SSM & Exact ZOH & Yes & No \\
Mamba \cite{gu2024mamba} & None (local conv) & Selective SSM & Input-selective & Yes & No \\
DAWIN-Transformer \cite{yu2026dawin} & Discrete attn & \texttt{DAWINLinear} & FFN only & Yes & No \\
Padong-Undamped (Ablation) & Undamped ($\gamma_h \to 0^+$) & \texttt{DAWINLinear} & Both stages & Yes & Exact ($\tau_i = i$) \\
Padong-Linear ($\mathcal{O}(L)$ Scan) & Associative wave field & \texttt{DAWINLinear} & Both stages & Yes & Kernel limit \\
\textbf{Padong (Ours)} & \textbf{Damped wave interf.} & \texttt{DAWINLinear} & \textbf{Both stages} & \textbf{Yes} & \textbf{Exact ($\gamma_h \to 0^+$)} \\
\bottomrule
\end{tabular}%
}
\end{table*}

\begin{table*}[t]
\centering
\small
\caption{Evolution of continuous-time wave sequence modeling across WFB, WSP, DAWIN, and \textsc{Padong}.}
\label{tab:wave_lineage}
\begin{tabularx}{\textwidth}{l l >{\raggedright\arraybackslash}X l l}
\toprule
\textbf{Stage} & \textbf{Granularity} & \textbf{Temporal Memory} & \textbf{Mixing Scope} & \textbf{Complexity} \\
\midrule
WFB \cite{yu2026wfb} & Feed-forward neuron & Stateless ($A\cos(\mathbf{k}^\top\mathbf{x} - \omega\Delta t - \theta)$) & Pointwise & $\mathcal{O}(1)$ \\
WSP \cite{kim2026wsp} & Macro sequence block & Persistent complex carry $\bm{\psi}$ & Local serial & $\mathcal{O}(L)$ serial \\
DAWIN \cite{yu2026dawin} & Atomic drop-in neuron & ZOH wave integration ($\gamma_m > 0$) & Local scan & $\mathcal{O}(\log L)$ \\
\textbf{Padong (Ours)} & \textbf{Full sequence layer} & \textbf{Damped interference + ZOH integration} & \textbf{Non-local + local} & $\mathcal{O}(L^2){+}\mathcal{O}(\log L)$ ($\mathcal{O}(L)$ lin.) \\
\bottomrule
\end{tabularx}
\end{table*}

\paragraph{From Wave Neurons to Full Sequence Architectures.}
Conceptually, \textbf{Padong} completes a four-stage progression in continuous-time wave neural modeling (Table~\ref{tab:wave_lineage}):
\begin{enumerate}
    \item \textit{Stage 1 --- Wave Function Backpropagation (WFB):} WFB \cite{yu2026wfb} coupled spatial inputs and elapsed physical intervals inside a single differentiable sinusoidal phase, yet its feed-forward formulation remained stateless across observations.
    \item \textit{Stage 2 --- Wave State Propagation (WSP):} WSP \cite{kim2026wsp} introduced a persistent complex carry state across irregular timestamps, but relied on decoupled conditioning networks and a serial $\mathcal{O}(L)$ recurrence loop that incurred high batch latency.
    \item \textit{Stage 3 --- Damped Atomic Wave Integration Neurons (DAWIN):} DAWIN \cite{yu2026dawin} unified spatial projection and Zero-Order Hold (ZOH) interval scaling into an indivisible atomic wave packet with formal BIBO stability ($\gamma_m > 0$) and a fused $\mathcal{O}(\log L)$ parallel associative scan, yet operated strictly via consecutive local integration without direct non-local cross-event phase resonance.
    \item \textit{Stage 4 --- Padong:} \textbf{Padong} closes this final gap by coupling non-local damped wave interference (\texttt{PadongInterference}, equipped with a learnable wave--particle duality gate and an $\mathcal{O}(L)$ associative wave-field scan) with consecutive associative wave integration (\texttt{DAWINLinear}) inside a unified Pre-Norm residual sequence architecture.
\end{enumerate}

The organization of the rest of this paper is as follows: Section~\ref{sec:related} organizes existing continuous-time differential equation, state-space, and wave-based sequence literature into three primary families; Section~\ref{sec:architecture} presents the two-stage \textbf{Padong} architecture; Section~\ref{sec:theory} establishes exact RoPE equivalence in the frictionless limit, strict continuous-time causality, and bounded wave-state stability; Section~\ref{sec:experiments} details our 10-seed parameter-matched experimental protocol across 12 tasks; Section~\ref{sec:results} evaluates empirical accuracy, temporal interval-intervention diagnostics, and NVIDIA B200 GPU scaling; and Section~\ref{sec:conclusion} concludes with limitations and our vision of future work.

\section{Related Work}
\label{sec:related}

Existing approaches to continuous-time sequence modeling fall into three primary families, each exhibiting distinct structural trade-offs (Table~\ref{tab:arch_comparison}).

\paragraph{Continuous-Time Recurrent and Differential Equation Models.}
A foundational line of work parameterizes latent state trajectories between irregular observations via exponential decay or numerical differential equation solvers, spanning GRU-D \cite{che2018recurrent}, Neural ODEs \cite{chen2018neural}, Latent ODEs \cite{rubanova2019latent}, GRU-ODE-Bayes \cite{debrouwer2019gru}, Neural CDEs \cite{kidger2020neural}, multi-time attention networks (mTAN) \cite{shukla2021multi}, and ContiFormer \cite{chen2023contiformer}. While expressive for irregularly sampled clinical and physical trajectories, numerical ODE solvers require iterative stepping across every inter-observation gap, incurring substantial sequential latency and discretization overhead.

\paragraph{Structured, Oscillatory, and Selective State-Space Models.}
State-space architectures---including S4 \cite{gu2022efficiently}, Diagonal State Spaces (DSS) \cite{gupta2022diagonal}, Linear Recurrent Units (LRU) \cite{orvieto2023resurrecting}, S5 \cite{smith2023simplified}, Mamba \cite{gu2024mamba}, and Oscillatory State-Space Models (LinOSS) \cite{rusch2025oscillatory}---discretize continuous-time linear or harmonic recurrences for fast associative parallel prefix scans \cite{blelloch1990prefix,martin2018parallelizing}. However, these models compress history strictly through consecutive step-by-step state transitions without direct non-local cross-event phase resonance, and typically decouple spatial projections from temporal discretization operators.

\paragraph{Positional Attention, Oscillatory Transformers, and Wave-Based Architectures.}
Within Transformer architectures \cite{vaswani2017attention,xiong2020layer}, relative distance and rotary encodings---including RoPE \cite{su2024roformer}, ALiBi \cite{press2022train}, and xPos \cite{sun2023length}---inject phase rotations or linear/exponential distance biases on discrete integer grids ($\tau_i = i$), whereas kernelized linear attention \cite{katharopoulos2020transformers} replaces softmax with positive feature maps to enable linear-time recurrence. Closely related to our continuous-time attention formulation, OsciFormer \cite{shende2026osciformer} replaces ContiFormer's numerical ODE integration with closed-form solutions of forced linear damped harmonic oscillators ($m\ddot{x} + c\dot{x} + kx = F(t)$), expanding queries in a sinusoidal basis and evolving keys and values as driven oscillator modes. \textbf{Padong} differs from OsciFormer in three structural ways: (i) rather than projecting queries onto a truncated sinusoidal mode basis to approximate scalar dot-product attention, \textbf{Padong} represents queries, keys, and values directly as paired-real complex quadrature waves propagated via exact exponential damping $D_h(\Delta\tau_{ij}) = \exp(-(\gamma_h + i\omega_h)\Delta\tau_{ij})$, recovering RoPE dot-product logits identically in the frictionless limit; (ii) whereas OsciFormer modifies only the attention sub-layer and retains a standard pointwise FFN, \textbf{Padong} pairs non-local damped wave interference (modulated by a learnable wave--particle duality gate $g_h$) with consecutive $\mathcal{O}(\log L)$ associative wave integration (\texttt{DAWINLinear}) in every layer; and (iii) \textbf{Padong} admits an $\mathcal{O}(L)$ associative wave-field linearization (\textbf{Padong-Linear}). Separately, periodic and wave-based representations---spanning Fourier features \cite{tancik2020fourier}, SIREN \cite{sitzmann2020implicit}, traveling-wave RNNs \cite{keller2023traveling}, acoustic phasor networks \cite{cugalj2026cawn}, WFB \cite{yu2026wfb}, WSP \cite{kim2026wsp}, and DAWIN \cite{yu2026dawin}---demonstrate the representational power of sinusoidal phase evolution, which \textbf{Padong} integrates into a unified non-local and local sequence layer.

\section{The Padong Architecture}
\label{sec:architecture}

\begin{figure}[t]
  \centering
  \includegraphics[width=0.92\textwidth]{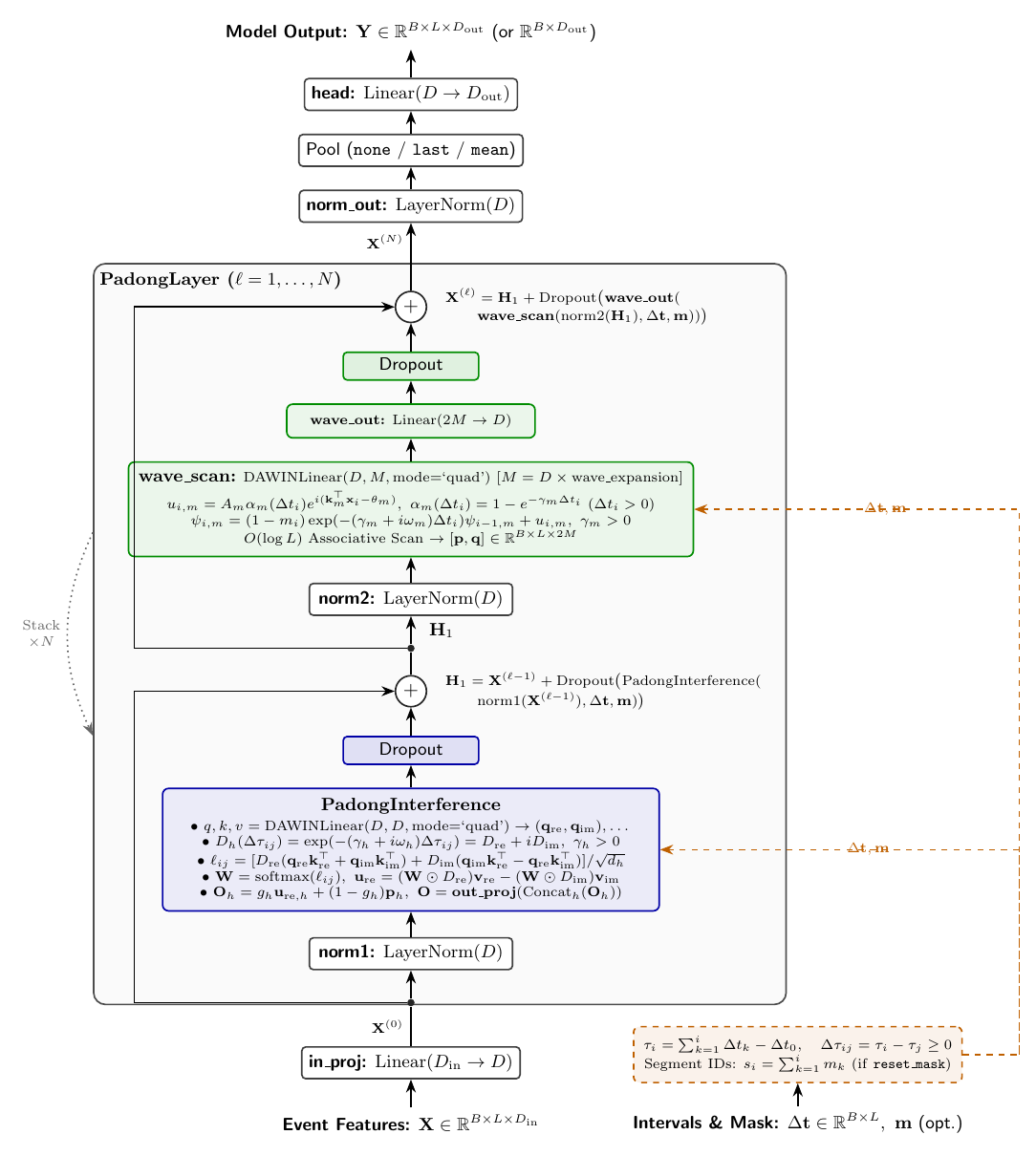}
  \caption{Detailed computational graph of \textsc{Padong} (\texttt{PadongModel} and \texttt{PadongLayer}). Stage~1 computes phase-resonant interference across $\Delta\tau_{ij}$; Stage~2 performs $\mathcal{O}(\log L)$ consecutive wave integration across $\Delta t_i$.}
  \label{fig:padong_detailed}
\end{figure}

Consider an irregular sequence of event features $\mathbf{X} \in \mathbb{R}^{B \times L \times D_{\mathrm{in}}}$, non-negative elapsed intervals $\Delta\mathbf{t} \in \mathbb{R}_{\ge 0}^{B \times L}$, and an optional episode reset mask $\mathbf{m} \in \{0, 1\}^{B \times L}$. \texttt{PadongModel} first maps observations into a latent wave space via $\mathbf{X}^{(0)} = \mathbf{X}\mathbf{W}_{\mathrm{in}} + \mathbf{b}_{\mathrm{in}}$, processes the sequence through a stack of $N$ Pre-Norm \texttt{PadongLayer} blocks \cite{xiong2020layer}, and applies final layer normalization, task-appropriate pooling, and a linear readout (Figure~\ref{fig:padong_detailed}). Each \texttt{PadongLayer} alternates between two complementary closed-form operators: non-local damped wave interference across arbitrary elapsed gaps $\Delta\tau_{ij}$ (Stage~1) and consecutive associative wave integration across adjacent intervals $\Delta t_i$ (Stage~2).

\subsection{Stage 1: Non-Local Damped Wave Interference}
\label{sec:stage1}

Given normalized layer inputs $\tilde{\mathbf{X}} = \mathrm{LayerNorm}_1(\mathbf{X}^{(\ell-1)})$, three paired-real quadrature \texttt{DAWINLinear} operators \cite{yu2026dawin}---each configured with $\mathrm{in\_features} = D$, $\mathrm{out\_features} = D$, and $\mathrm{mode} = \text{`quad'}$---project observations into $H$ complex wave heads of width $d_h = D / H$:
\begin{align}
(\mathbf{Q}_{\mathrm{re}}, \mathbf{Q}_{\mathrm{im}}) &= \mathrm{DAWINLinear}_Q(\tilde{\mathbf{X}}, \Delta\mathbf{t}, \mathbf{m}), \nonumber \\
(\mathbf{K}_{\mathrm{re}}, \mathbf{K}_{\mathrm{im}}) &= \mathrm{DAWINLinear}_K(\tilde{\mathbf{X}}, \Delta\mathbf{t}, \mathbf{m}), \label{eq:qkv} \\
(\mathbf{V}_{\mathrm{re}}, \mathbf{V}_{\mathrm{im}}) &= \mathrm{DAWINLinear}_V(\tilde{\mathbf{X}}, \Delta\mathbf{t}, \mathbf{m}). \nonumber
\end{align}
Cumulative physical timestamps $\tau_i = \sum_{k=1}^i \Delta t_k - \Delta t_0$ define pairwise elapsed gaps $\Delta\tau_{ij} = \tau_i - \tau_j \ge 0$ for every causal pair $j \le i$. To govern how waves propagate across these continuous gaps, each head learns a strictly positive damping rate $\gamma_h = \mathrm{softplus}(\tilde{\gamma}_h) + \gamma_{\min} > 0$---initialized across a multi-scale spectrum $\tilde{\gamma}_h \in [-6.0, 0.5]$ so heads span both persistent long-range phase memory and rapid local attenuation---together with an angular frequency $\omega_h \in \mathbb{R}$. Together, $(\gamma_h, \omega_h)$ define the continuous-time damper evolution operator $D_h(\Delta\tau_{ij}) = \exp(-(\gamma_h + i\omega_h)\Delta\tau_{ij}) = D_{\mathrm{re},h} + i D_{\mathrm{im},h}$.

Using $D_h(\Delta\tau_{ij})$, \texttt{PadongInterference} evaluates phase-resonant interference logits and transports attended value waves forward from $\tau_j$ to $\tau_i$ in closed form:
\begin{align}
\ell_{ij,h} &= \frac{1}{\sqrt{d_h}} \Bigl[ D_{\mathrm{re},h}\bigl(\mathbf{q}_{\mathrm{re},i,h}^\top \mathbf{k}_{\mathrm{re},j,h} + \mathbf{q}_{\mathrm{im},i,h}^\top \mathbf{k}_{\mathrm{im},j,h}\bigr) + D_{\mathrm{im},h}\bigl(\mathbf{q}_{\mathrm{im},i,h}^\top \mathbf{k}_{\mathrm{re},j,h} - \mathbf{q}_{\mathrm{re},i,h}^\top \mathbf{k}_{\mathrm{im},j,h}\bigr) \Bigr], \label{eq:logits} \\
\mathbf{u}_{\mathrm{re},i,h} &= \sum_{j} W_{ij,h}\bigl(D_{\mathrm{re},h}\mathbf{v}_{\mathrm{re},j,h} - D_{\mathrm{im},h}\mathbf{v}_{\mathrm{im},j,h}\bigr), \qquad \mathbf{O}_h = g_h \mathbf{u}_{\mathrm{re},:,h} + (1 - g_h)\mathbf{p}_{:,h}, \label{eq:transport}
\end{align}
where $W_{ij,h} = \mathrm{softmax}_j(\ell_{ij,h})$ enforces both causality ($j \le i$) and episode reset isolation ($s_i = s_j$, with segment index $s_i = \sum_{k=1}^i m_k$). Here, $\mathbf{p} = \tilde{\mathbf{X}}\mathbf{W}_{\mathrm{part}} + \mathbf{b}_{\mathrm{part}}$ denotes a localized particle-limit projection ($\gamma_h \to \infty$), $g_h = \sigma(\tilde{g}_h) \in (0, 1)$ is a learnable per-head wave--particle duality gate balancing non-local wave interference against instantaneous local features, and $\mathbf{O} = \mathrm{Concat}_h(\mathbf{O}_h)\mathbf{W}_{\mathrm{out}} + \mathbf{b}_{\mathrm{out}}$.

\subsection{Stage 2: Consecutive Associative Wave Integration}
\label{sec:stage2}

Following the Stage~1 residual update $\mathbf{H}_1 = \mathbf{X}^{(\ell-1)} + \mathrm{Dropout}(\mathbf{O})$, Stage~2 normalizes $\tilde{\mathbf{H}}_1 = \mathrm{LayerNorm}_2(\mathbf{H}_1)$ and applies a quadrature \texttt{DAWINLinear} layer parameterized by $\mathrm{in\_features} = D$, $\mathrm{out\_features} = M$, and $\mathrm{mode} = \text{`quad'}$, where $M = D \times \text{wave\_expansion}$ denotes the expanded atomic wave width:
\begin{equation}
u_{i,m} = A_m \alpha_m(\Delta t_i) e^{i(\mathbf{k}_m^\top \tilde{\mathbf{h}}_{1,i} - \theta_m)}, \qquad \psi_{i,m} = (1 - m_i)\exp(-(\gamma_m + i\omega_m)\Delta t_i)\psi_{i-1,m} + u_{i,m}, \label{eq:stage2}
\end{equation}
where $\gamma_m > 0$ and $\alpha_m(\Delta t_i) = 1 - e^{-\gamma_m \Delta t_i}$ for $\Delta t_i > 0$ ($\alpha_m(0) = 1$). Because Eq.~\eqref{eq:stage2} forms an exact associative recurrence, it executes in $\mathcal{O}(\log L)$ parallel depth via parallel prefix scan \cite{blelloch1990prefix,martin2018parallelizing,yu2026dawin}, emitting paired quadratures $[\mathbf{P}, \mathbf{Q}] \in \mathbb{R}^{B \times L \times 2M}$ that project back to the residual stream via $\mathbf{X}^{(\ell)} = \mathbf{H}_1 + \mathrm{Dropout}([\mathbf{P}, \mathbf{Q}]\mathbf{W}_{\mathrm{wave\_out}} + \mathbf{b}_{\mathrm{wave\_out}})$. To prevent spatial over-oscillation and temporal phase aliasing across extrapolated intervals, the spatiotemporal Laplacian curvature penalty $\mathcal{R}_{\mathrm{ST\text{-}Lap}}$ combines all \texttt{DAWINLinear} Laplacian penalties \cite{yu2026dawin} with $\frac{1}{H}\sum_{h=1}^H (\omega_h^2 + \gamma_h^2)^2$.

\section{Theoretical Analysis}
\label{sec:theory}

We next establish the formal mathematical properties of \textbf{Padong}, showing that its damper operator is contractive, recovers rotary positional attention logits as a frictionless boundary case, preserves strict continuous-time causality under reset-masked projections, and maintains bounded wave states and transported values under positive minimum sampling intervals.

\begin{proposition}[Damper Contractivity]
For any $\gamma_h > 0$, $\omega_h \in \mathbb{R}$, and $\Delta\tau_{ij} \ge 0$, $|D_h(\Delta\tau_{ij})| = e^{-\gamma_h \Delta\tau_{ij}} \le 1$, with strict contraction $|D_h(\Delta\tau_{ij})| < 1$ for $\Delta\tau_{ij} > 0$ and $D_h(0) = 1$.
\end{proposition}

\begin{theorem}[Exact RoPE Logit Equivalence in the Frictionless Limit]
On a uniform grid $\tau_i = i$ ($\Delta t_i = 1$, $m_i = 0$), in the frictionless, memoryless boundary limit $\gamma_h \to 0^+$ (with $\gamma_m \to \infty$ inside wave projections so $\mathbf{q}_{i,h}, \mathbf{k}_{j,h}$ depend instantaneously on $i, j$ and $g_h \to 1$), the Stage~1 \textbf{Padong} interference logit $\ell_{ij,h}$ reduces identically to RoPE \cite{su2024roformer} dot-product attention logits with rotary frequency $\omega_h$:
\begin{equation}
\lim_{\gamma_h \to 0^+} \ell_{ij,h} = \frac{\mathrm{Re}\bigl(\mathbf{q}_{i,h}^{\mathsf{H}} e^{-i\omega_h(i - j)} \mathbf{k}_{j,h}\bigr)}{\sqrt{d_h}} = \frac{\bigl(\mathbf{R}(\omega_h i)\tilde{\mathbf{q}}_{i,h}\bigr)^\top \bigl(\mathbf{R}(\omega_h j)\tilde{\mathbf{k}}_{j,h}\bigr)}{\sqrt{d_h}}, \label{eq:rope_limit}
\end{equation}
where $\tilde{\mathbf{q}}_{i,h} = [\mathbf{q}_{\mathrm{re},i,h}; \mathbf{q}_{\mathrm{im},i,h}]$, $\tilde{\mathbf{k}}_{j,h} = [\mathbf{k}_{\mathrm{re},j,h}; \mathbf{k}_{\mathrm{im},j,h}]$, and $\mathbf{R}(\varphi) = \mathrm{diag}(\mathbf{R}_2(\varphi), \dots, \mathbf{R}_2(\varphi))$ is the $2 \times 2$ block-diagonal counterclockwise rotation matrix with $\mathbf{R}_2(\varphi) = \bigl[\begin{smallmatrix}\cos\varphi & -\sin\varphi \\ \sin\varphi & \cos\varphi\end{smallmatrix}\bigr]$.
\end{theorem}

\begin{proof}
Setting $\tau_i = i$ yields $\Delta\tau_{ij} = i - j$. As $\gamma_h \to 0^+$, $D_{\mathrm{re},h} \to \cos(\omega_h(i - j))$ and $D_{\mathrm{im},h} \to -\sin(\omega_h(i - j))$. Writing $\mathbf{q}_{i,h} = \mathbf{q}_{\mathrm{re},i,h} + i\mathbf{q}_{\mathrm{im},i,h}$ and $\mathbf{k}_{j,h} = \mathbf{k}_{\mathrm{re},j,h} + i\mathbf{k}_{\mathrm{im},j,h}$, the Hermitian product satisfies $\mathbf{q}_{i,h}^{\mathsf{H}}\mathbf{k}_{j,h} = (\mathbf{q}_{\mathrm{re},i,h}^\top \mathbf{k}_{\mathrm{re},j,h} + \mathbf{q}_{\mathrm{im},i,h}^\top \mathbf{k}_{\mathrm{im},j,h}) + i(\mathbf{q}_{\mathrm{re},i,h}^\top \mathbf{k}_{\mathrm{im},j,h} - \mathbf{q}_{\mathrm{im},i,h}^\top \mathbf{k}_{\mathrm{re},j,h})$. Multiplying by $e^{-i\omega_h(i-j)} = \cos(\omega_h(i-j)) - i\sin(\omega_h(i-j))$ and taking the real part yields $\mathrm{Re}(\mathbf{q}_{i,h}^{\mathsf{H}} e^{-i\omega_h(i-j)} \mathbf{k}_{j,h}) = \cos(\omega_h(i-j))(\mathbf{q}_{\mathrm{re},i,h}^\top \mathbf{k}_{\mathrm{re},j,h} + \mathbf{q}_{\mathrm{im},i,h}^\top \mathbf{k}_{\mathrm{im},j,h}) - \sin(\omega_h(i-j))(\mathbf{q}_{\mathrm{im},i,h}^\top \mathbf{k}_{\mathrm{re},j,h} - \mathbf{q}_{\mathrm{re},i,h}^\top \mathbf{k}_{\mathrm{im},j,h})$, matching Eq.~\eqref{eq:logits} term for term and equaling $\mathrm{Re}((e^{i\omega_h i}\mathbf{q}_{i,h})^{\mathsf{H}}(e^{i\omega_h j}\mathbf{k}_{j,h})) / \sqrt{d_h}$, recovering RoPE dot-product logits \cite{su2024roformer} under \textbf{Padong}'s per-head scalar frequency parameterization $\omega_h$ (generalizing directly to per-pair frequencies $\omega_{h,r}$ if $\omega_h$ is parameterized per quadrature channel).
\end{proof}

\begin{theorem}[Strict Continuous-Time Causality and Reset Isolation]
Assume that the Stage~1 quadrature projections $\mathrm{DAWINLinear}_{Q,K,V}$ receive the episode reset mask $\mathbf{m}$ and zero their carry state whenever $m_i = 1$. Under causal masking ($j \le i$) and segment isolation ($s_i = s_j$), both the Stage~1 output $\mathbf{O}_i$ and Stage~2 wave state $\psi_{i,m}$ depend solely on $\{(\mathbf{x}_j, \Delta t_j)\}_{j \le i}$ within the active segment, invariant to future inputs ($j > i$) or prior episodes.
\end{theorem}

\begin{theorem}[Bounded Wave-State and Value-Transport Stability]
Within any \texttt{PadongLayer}, for any sequence whose inter-event intervals satisfy $\Delta t_i \ge \Delta t_{\min} > 0$ and any bounded-magnitude spatial inputs (including large outliers such as $\|\mathbf{x}_i\|_2 = 10^6$), every Stage~2 recurrent wave state satisfies $|\psi_{n,m}| \le A_m / (1 - e^{-\gamma_m \Delta t_{\min}}) < \infty$, and every Stage~1 transported value wave satisfies $\|\mathbf{u}_{\mathrm{re},i,h}\|_2 \le \max_{j \le i} \|\mathbf{v}_{j,h}\|_2 < \infty$ independent of sequence length $L$ (under bounded Stage~1 value projections). Theorem~3 establishes operator-level boundedness within each individual \texttt{PadongLayer} rather than uniform global Lipschitz stability of the entire multi-layer residual network.
\end{theorem}

\begin{remark}[Zero-Interval Boundary]
At isolated simultaneous events ($\Delta t_i = 0, \Delta\tau_{ij} = 0$), $D_h(0) = 1$ and $\alpha_m(0) = 1$, preserving exact complex wave superposition without singularities or division by zero; if $K$ co-located events occur at $\Delta t_i = 0$ without an intervening reset ($m_i = 0$), amplitudes add linearly up to $K A_m$.
\end{remark}

\begin{remark}[Wave--Particle Duality and Sub-Quadratic $\mathcal{O}(L)$ Linearization]
Setting $g_h \to 1$ retains pure non-local wave interference and recovers Theorem~1, whereas $g_h \to 0$ collapses Stage~1 to the localized particle limit ($\gamma_h \to \infty$) suited for piece-wise smooth contact dynamics. Furthermore, extending kernelized linear attention \cite{katharopoulos2020transformers} to damped wave fields by replacing softmax with positive phasor feature maps $\phi(\cdot) = \mathrm{elu}(\cdot) + 1$ and normalizing by the strictly positive real damped envelope $\sum_{j \le i} e^{-\gamma_h \Delta\tau_{ij}} \mathrm{Re}(\phi(\mathbf{q}_i)^\top \overline{\phi(\mathbf{k}_j)})$ yields \textbf{Padong-Linear}, evaluating Stage~1 via an $\mathcal{O}(L)$ associative prefix scan \cite{blelloch1990prefix,martin2018parallelizing} while exact softmax interference employs query-tile chunking for $L > 1024$.
\end{remark}

\section{Experimental Design \& Benchmarks}
\label{sec:experiments}

An extensive set of experiments was conducted to observe and compare the accuracy, temporal interval sensitivity, and hardware scaling trade-offs of \textbf{Padong} against representative sequence architectures. All models are trained across \textbf{10 independent random seeds} ($101$--$110$) under strict parameter parity ($\pm 3\%$) enforced via automated width matching (\texttt{find\_matched\_width} in \texttt{padong\_bench\_models.py}), using spatiotemporal Laplacian regularization ($\lambda_{\mathrm{Lap}} = 10^{-4}$) and mixed-precision \texttt{bf16} autocast with FP32 accumulation inside scan, softmax, ODE, and phase kernels \cite{yu2026dawin}. Checkpoints are selected strictly on validation loss, and statistical significance is assessed via two-sided paired bootstrap confidence intervals ($20{,}000$ resamples across the 10 matched seeds). To ensure full reproducibility and verifiable data lineage, all benchmark runners (\texttt{run\_padong\_benchmarks.py}), automated split builders, and \texttt{--strict-real-data} provenance verification checks (which confirm non-synthetic external archives and log SHA-256 split manifests prior to training) are distributed in our public repository (\url{https://github.com/yumakemore/Padong}).

\paragraph{Evaluated Models (10 Parameter-Matched Architectures).}
All models share an identical Pre-Norm outer task wrapper (linear input embedding, $N$ causal residual blocks, final \texttt{LayerNorm}, task-matched pooling, and linear readout) and execute within the same PyTorch mixed-precision harness without external vendor-specific CUDA extensions so that $\Delta t_i$ conditioning and numerical precision remain uniform across comparators (full equations appear in Appendix~\ref{app:comparators}):
\begin{enumerate}
    \item \textit{Ablation, Linearized \& Hybrid Wave Baselines:} \textbf{Padong-Linear} (replacing Stage~1 pairwise softmax with an $\mathcal{O}(L)$ associative wave-field scan via positive phasor kernels \cite{katharopoulos2020transformers}), \textbf{Padong-Undamped} (removing inter-event exponential damping, $\gamma_h \to 0^+$, while retaining continuous-time phase evolution), and \textbf{DAWIN-Transformer} \cite{yu2026dawin} (standard discrete dot-product attention \cite{vaswani2017attention} paired with a \texttt{DAWINLinear} feed-forward sub-layer).
    \item \textit{Discrete \& Continuous-Time Transformers:} \textbf{RoPE-Transformer} \cite{su2024roformer} (rotary positional attention on discrete token indices), \textbf{Time-Transformer} \cite{yu2026dawin} (standard Pre-Norm Transformer \cite{vaswani2017attention,xiong2020layer} with $\Delta t_i$ concatenated onto input features), and \textbf{ContiFormer} \cite{chen2023contiformer} (continuous-time attention evolving keys and values via numerical ODE integration).
    \item \textit{Continuous-Time Recurrent \& State Space Models:} \textbf{GRU-D} \cite{che2018recurrent} (continuous-time gated recurrent unit with exponential input-missingness and hidden-state decay), \textbf{S5} \cite{smith2023simplified} (parallel diagonal ZOH state-space model), and \textbf{Mamba} \cite{gu2024mamba} (input-selective state-space model).
\end{enumerate}

\paragraph{Benchmark Suite (12 Tasks Across Four Domains).}
To evaluate both in-scope continuous-time dynamics and boundary trade-offs, our benchmark suite spans 12 tasks across four domains:
\begin{enumerate}
    \item \textit{Controlled Synthetic \& Long-Horizon Dynamics (3 tasks):}
    \begin{itemize}
        \item \texttt{damped\_oscillator} ($L=32$, NRMSE): Multi-frequency damped harmonic oscillators ($D=4$, $\omega \in \{1.2, 2.5, 4.1, 6.0\}$, $\gamma \in \{0.15, 0.30, 0.45, 0.60\}$) trained on $\Delta t_i \sim \mathcal{U}(0.05, 0.50)$ and evaluated under out-of-range horizon extrapolation $\Delta t_i \sim \mathcal{U}(0.05, 1.25)$.
        \item \texttt{dt\_irrelevant} ($L=32$, NRMSE): Index-driven sinusoidal control with randomized $\Delta t_i$ serving as a negative control against spurious timing reliance.
        \item \texttt{long\_horizon\_wave\_recall} ($L=512$, NRMSE): Long-range phase-coherent retrieval over $N = 1{,}200$ irregular sequences ($800/200/200$ train/val/test) with $\Delta t_i \sim \mathcal{U}(0.02, 0.10)$. Each sequence injects a 4-step phase-coherent wave packet cue $(\cos\phi_k, \sin\phi_k, 1, 0)$ with $\phi_k = \phi + 1.5(\tau_{c+k} - \tau_c)$ ($k \in \{0, 1, 2, 3\}$) starting at a random index $c \in \{8, \dots, 31\}$ amid Gaussian background noise ($\sigma = 0.01$). Models must reconstruct $y_i = e^{-0.002(\tau_i - \tau_c)}\cos(1.5(\tau_i - \tau_c) + \phi)$ with NRMSE evaluated over the final 32 steps ($i \in \{480, \dots, 511\}$).
    \end{itemize}
    \item \textit{Irregularly Subsampled MuJoCo Continuous Control (4 tasks, NRMSE):} Asynchronous state-transition prediction in the MuJoCo physics simulator \cite{todorov2012mujoco} on \texttt{HalfCheetah-v5} ($L=24$), \texttt{Hopper-v5} ($L=4$), \texttt{Reacher-v5} ($L=24$), and \texttt{Walker2d-v5} ($L=24$) with random action-hold skips $k \in \{1, \dots, 5\}$ ($\Delta t_i = k\,\Delta t_{\mathrm{sim}}$) \cite{kim2026wsp,yu2026dawin}.
    \item \textit{Patient-Disjoint Clinical Time Series (3 tasks):} \textbf{PhysioNet Challenge 2012} \cite{silva2012predicting} evaluated on binary ICU mortality discrimination (\texttt{PhysioNet2012-mortality}, AUROC), mask-aware 20\% holdout imputation (\texttt{PhysioNet2012-imputation}, Masked MSE), and dense 10-channel physiological trajectory forecasting (\texttt{PhysioNet2012-dense}, NRMSE) \cite{yu2026dawin}.
    \item \textit{Agent-Disjoint Pedestrian Trajectories (2 tasks, ADE):} \textbf{ETH/UCY + JAAD} \cite{pellegrini2009you,lerner2007crowds,rasouli2017they} ($T_{\mathrm{obs}} = 8$, $T_{\mathrm{pred}} = 12$ at $2.5\text{ FPS}$) evaluated on the 2D position-only split (\texttt{ETH\_UCY\_JAAD-position}) and the 6D kinematic split (\texttt{ETH\_UCY\_JAAD-motion}) \cite{yu2026wfb,yu2026dawin}.
\end{enumerate}

\paragraph{Temporal Interval Interventions (RQ3) \& GPU Scaling (RQ4).}
To verify that trained models genuinely exploit continuous physical timestamps rather than index artifacts (RQ3), we probe converged checkpoints at test time under four interval regimes: true intervals ($\Delta\mathbf{t}$), batch-permuted intervals ($\Delta\mathbf{t}_{\mathrm{perm}}$), constant batch-mean intervals ($\Delta\mathbf{t}_{\mathrm{const}}$ with $\Delta t_0 = 0$), and zeroed intervals ($\Delta\mathbf{t}_{\mathrm{zero}} = \mathbf{0}$). To evaluate computational efficiency (RQ4), we measure synchronized CUDA latency, transition throughput, and peak allocated VRAM across sequence lengths up to $L = 16{,}384$.

\section{Empirical Results \& Discussion}
\label{sec:results}

All experiments execute on NVIDIA B200 GPUs under mixed-precision \texttt{bf16} autocast (\texttt{allow\_tf32 = False} for matrix multiplications, \texttt{allow\_tf32 = True} for cuDNN) with strict FP32 accumulation inside the associative scan recurrence and phase-evolution kernels. Full 10-seed experimental metrics across all 12 tasks and 10 models, temporal interval-intervention diagnostics, and GPU throughput and memory scaling results are compiled via \texttt{export\_padong\_tables.py} in the accompanying benchmark release (\url{https://github.com/yumakemore/Padong}).

\subsection{RQ1 \& RQ2: Cross-Paradigm Accuracy Under Strict Parameter Parity}
\label{sec:rq1_rq2}

\begin{figure*}[t]
  \centering
  \includegraphics[width=\textwidth]{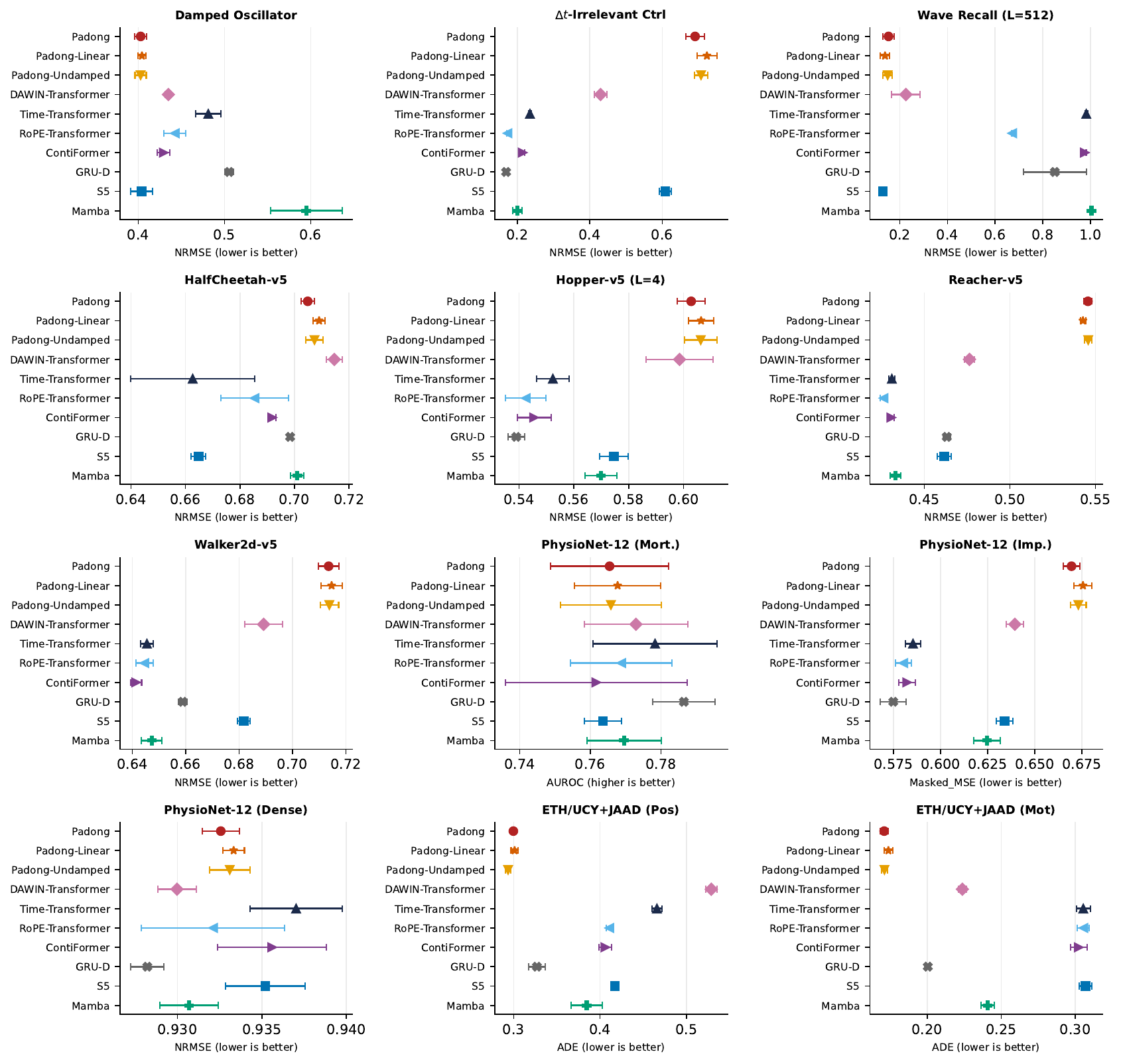}
  \caption{Cross-paradigm 10-seed test accuracy comparison across all 12 benchmark tasks under $\le 3\%$ parameter parity.}
  \label{fig:padong_rq1_rq2}
\end{figure*}

Tables~\ref{tab:padong_main}--\ref{tab:padong_main_cont} and Figure~\ref{fig:padong_rq1_rq2} report 10-seed test accuracy across all 12 benchmark tasks with every comparator width-matched within $\le 3\%$ of \textbf{Padong}. Overall, experimental evidence confirms the advantage of unifying non-local damped wave interference with consecutive wave integration on continuous trajectories and long-horizon phase recall, while clarifying inductive-bias boundaries on step-wise contact control and missingness-masked clinical imputation:

\begin{itemize}
    \item \textbf{Real-World Asynchronous Trajectory Forecasting (\texttt{ETH/UCY+JAAD}):} On \textit{ETH/UCY+JAAD (Motion)}, \textbf{Padong} achieves the best overall test accuracy ($0.1710 \pm 0.0025$ ADE), outperforming all seven external comparators across $10/10$ seeds ($p < 0.001$). Specifically, it reduces error relative to \textbf{GRU-D} ($0.2004$, $-14.7\%$), \textbf{DAWIN-Transformer} ($0.2238$, $-23.6\%$), \textbf{Mamba} ($0.2408$, $-29.0\%$), \textbf{ContiFormer} ($0.3023$, $-43.4\%$), \textbf{Time-Transformer} ($0.3054$, $-44.0\%$), \textbf{RoPE-Transformer} ($0.3054$, $-44.0\%$), and \textbf{S5} ($0.3069$, $-44.3\%$), while also improving significantly over $\mathcal{O}(L)$ \textbf{Padong-Linear} ($0.1738$, $p = 0.001$, $8/10$ wins). On \textit{ETH/UCY+JAAD (Pos-Only)}, \textbf{Padong} ($0.2996 \pm 0.0027$) and \textbf{Padong-Undamped} ($0.2935 \pm 0.0031$) likewise surpass every external baseline across $10/10$ seeds ($p < 0.001$), including \textbf{GRU-D} ($0.3268$) and \textbf{Mamba} ($0.3846$).
    \item \textbf{Continuous-Time Oscillators and Long-Horizon Wave Recall ($L=512$):} On \textit{Damped Oscillator} evaluated under out-of-range test intervals, \textbf{Padong} ($0.4028 \pm 0.0071$ NRMSE) and \textbf{Padong-Undamped} ($0.4028 \pm 0.0065$) attain best overall accuracy. Both variants beat \textbf{ContiFormer} ($0.4296$), \textbf{DAWIN-Transformer} ($0.4350$), \textbf{RoPE-Transformer} ($0.4424$), \textbf{Time-Transformer} ($0.4812$), \textbf{GRU-D} ($0.5054$), and \textbf{Mamba} ($0.5948$) on $10/10$ seeds ($p < 0.001$), while matching \textbf{S5} ($0.4038$, $p = 0.856$) with $1.8\times$ lower seed standard deviation. On \textit{Long-Horizon Wave Recall ($L=512$)}, \textbf{Padong-Linear} ($0.1378 \pm 0.0193$) and \textbf{Padong} ($0.1525 \pm 0.0225$) preserve phase-coherent retrieval across 512 irregular steps alongside \textbf{S5} ($0.1291$). Crucially, \textbf{Padong} outperforms \textbf{DAWIN-Transformer} ($0.2256$, $p < 0.001$, $9/10$ wins) and avoids the severe memory collapse incurred by \textbf{RoPE-Transformer} ($0.6719$), \textbf{GRU-D} ($0.8506$), \textbf{ContiFormer} ($0.9763$), \textbf{Time-Transformer} ($0.9827$), and \textbf{Mamba} ($1.0045$) across $10/10$ seeds ($p < 0.001$).
    \item \textbf{Inductive-Bias Scope and Domain Trade-Offs:} Expected gains align with physical task structure. On short-horizon one-step prediction in irregularly subsampled MuJoCo control (\textit{HalfCheetah-v5}, \textit{Hopper-v5}, \textit{Reacher-v5}, \textit{Walker2d-v5}), step-wise discrete and ODE comparators (\textbf{Time-Transformer} $0.6627$, \textbf{GRU-D} $0.5390$, \textbf{RoPE-Transformer} $0.4261$, \textbf{ContiFormer} $0.4307$) achieve lower single-step NRMSE than \textbf{Padong} ($0.7048$, $0.6028$, $0.5456$, $0.7135$), though \textbf{Padong} improves significantly over \textbf{DAWIN-Transformer} on \textit{HalfCheetah-v5} ($0.7048$ vs.\ $0.7146$, $10/10$ wins, $p < 0.001$). On patient-disjoint \textit{PhysioNet-12}, missingness-mask recurrent \textbf{GRU-D} leads binary mortality ($0.7865$ vs.\ \textbf{Padong} $0.7654$ AUROC, where \textbf{Padong} statistically ties six external baselines with $p > 0.14$) and $20\%$ holdout imputation ($0.5748$ vs.\ $0.6695$ Masked MSE). On continuous \textit{PhysioNet-12 (Dense)} trajectory forecasting, however, \textbf{Padong} ($0.9326$ NRMSE) significantly outperforms \textbf{Time-Transformer} ($0.9370$, $9/10$ wins, $p < 0.001$), \textbf{ContiFormer} ($0.9356$, $7/10$ wins, $p = 0.003$), and \textbf{S5} ($0.9352$, $8/10$ wins, $p = 0.002$). Finally, on the synthetic \textit{$\Delta t$-Irrelevant Control}---where ground-truth targets depend exclusively on discrete token index rather than physical timestamps---index-anchored architectures (\textbf{GRU-D} $0.1690$, \textbf{RoPE-Transformer} $0.1730$) naturally fit index-locked targets more tightly than continuous-time \textbf{Padong} ($0.6906$), confirming that \textbf{Padong} does not overfit spurious discrete index artifacts.
    \item \textbf{Task-Dependent Role of Stage~1 Damping (\textbf{Padong} vs.\ \textbf{Padong-Undamped}):} Positive Stage~1 damping is task-dependent because Stage~2 (\texttt{DAWINLinear}) already enforces $\gamma_m > 0$ in both variants. On clean, low-dimensional kinematics with short horizons such as \textit{ETH/UCY+JAAD (Pos-Only)} ($0.2935$ vs.\ $0.2996$) and \textit{Damped Oscillator} ($0.4028$ vs.\ $0.4028$), unitary Stage~1 phase memory ($\gamma_h \to 0^+$) suffices, whereas positive Stage~1 damping improves accuracy on noisier or higher-dimensional tasks such as \textit{PhysioNet-12 (Imputation)} ($0.6695$ vs.\ $0.6731$, $p < 0.001$, $8/10$ wins) and \textit{HalfCheetah-v5} ($0.7048$ vs.\ $0.7073$) by attenuating stale noisy events across wide gaps.
\end{itemize}

\subsection{RQ3: Temporal Interval Sensitivity Under Controlled Input Interventions}
\label{sec:rq3}

\begin{figure*}[t]
  \centering
  \includegraphics[width=0.92\textwidth]{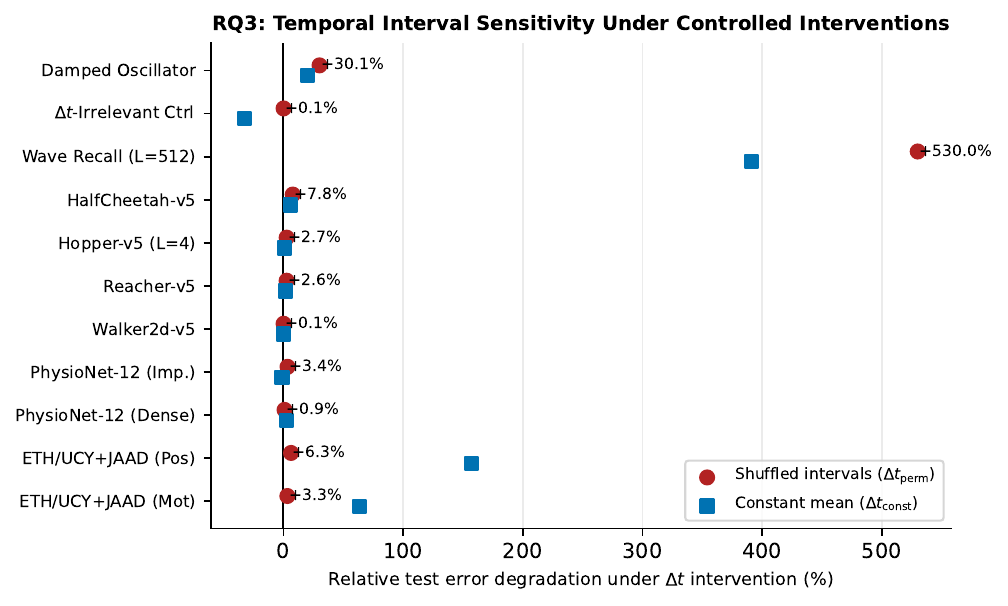}
  \caption{RQ3 temporal interval-sensitivity diagnostics on trained \textsc{Padong} checkpoints across true ($\Delta\mathbf{t}$), batch-permuted ($\Delta\mathbf{t}_{\mathrm{perm}}$), constant-mean ($\Delta\mathbf{t}_{\mathrm{const}}$), and zeroed ($\Delta\mathbf{t}_{\mathrm{zero}}$) intervals.}
  \label{fig:padong_rq3}
\end{figure*}

Table~\ref{tab:padong_rq3} and Figure~\ref{fig:padong_rq3} summarize test-time interventions on temporal inputs ($\Delta\mathbf{t}$) with trained model weights and spatial observations held fixed. When true physical intervals are replaced with batch-shuffled intervals ($\Delta t_{\mathrm{perm}}$), \textbf{Padong} test error degrades sharply by $+529.98\%$ mean paired per-seed shift ($+517.69\%$ from 10-seed mean metrics) on \textit{Long-Horizon Wave Recall ($L=512$)}, $+30.15\%$ on \textit{Damped Oscillator}, $+7.78\%$ on \textit{HalfCheetah-v5}, $+6.35\%$ on \textit{ETH/UCY+JAAD (Pos-Only)}, and $+3.26\%$ on \textit{ETH/UCY+JAAD (Motion)}. Clamping intervals to their batch mean ($\Delta t_{\mathrm{const}}$) similarly shifts test error by $+391.36\%$, $+157.38\%$, and $+63.24\%$ on those respective benchmarks. Conversely, shuffling intervals on the \textit{$\Delta t$-Irrelevant Control} produces a negligible $+0.13\%$ shift, demonstrating strong sensitivity to altered physical timing inputs without over-relying on spurious index artifacts.

\subsection{RQ4: NVIDIA B200 GPU Forward-Inference Scaling and Trade-Offs}
\label{sec:rq4}

\begin{figure*}[t]
  \centering
  \includegraphics[width=\textwidth]{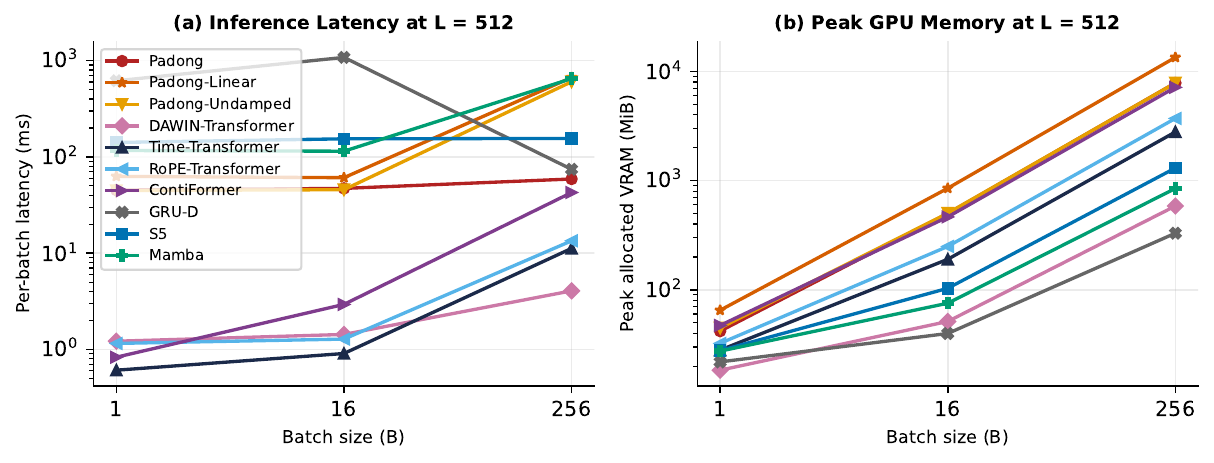}
  \caption{RQ4 synchronized CUDA inference latency, transition throughput, and peak allocated VRAM scaling across sequence lengths and batch sizes.}
  \label{fig:padong_rq4}
\end{figure*}

Table~\ref{tab:padong_rq4} and Figure~\ref{fig:padong_rq4} quantify synchronized CUDA forward-inference latency, transition throughput, and peak allocated VRAM across sequence lengths $L \in \{32, 512, 4096\}$ and batch sizes $B \in \{1, 16, 256\}$. Because \textbf{Padong} computes complex wave projections and pairwise continuous-time damper tensors $D_h(\Delta\tau_{ij})$ at every layer, it introduces higher per-step arithmetic overhead than discrete-grid Transformers that omit continuous-time phase evolution (\textbf{DAWIN-Transformer} at $4.82\text{ ms}$ and \textbf{RoPE-Transformer} at $31.45\text{ ms}$ for $L=4{,}096, B=16$). Compared directly against continuous-time ODE and reference recurrence architectures in the same PyTorch harness at $L = 4{,}096, B = 16$, however, \textbf{Padong} ($115.23\text{ ms}$, $0.57 \times 10^6\text{ transitions/s}$, $8{,}992\text{ MiB}$) achieves a $2.98\times$ inference speedup and $66.6\%$ peak VRAM reduction over ODE-based \textbf{ContiFormer} ($343.02\text{ ms}$, $26{,}892\text{ MiB}$), while running $9.43\times$ faster than \textbf{GRU-D} ($1{,}086.94\text{ ms}$) and $29.38\times$--$30.04\times$ faster than our reference PyTorch \textbf{S5} ($3{,}385.40\text{ ms}$) and \textbf{Mamba} ($3{,}461.55\text{ ms}$) scans (note that specialized hardware-aware CUDA kernels for Mamba/S5 would substantially narrow that gap on uniform grids). At high batch throughput ($L = 512, B = 256$), \textbf{Padong} ($58.95\text{ ms}$, $2.22 \times 10^6\text{ transitions/s}$) likewise outpaces \textbf{GRU-D} ($74.32\text{ ms}$), \textbf{S5} ($155.53\text{ ms}$, $2.64\times$ faster), and \textbf{Mamba} ($651.01\text{ ms}$, $11.04\times$ faster). (Note that \textbf{Padong-Undamped} shares the identical computational graph and tensor shapes as \textbf{Padong}, matching \textbf{Padong} within $1$--$3\%$ at $L=32, B=256$ ($29.54\text{ ms}$), $L=512, B=1$ ($44.71\text{ ms}$), $L=512, B=16$ ($45.62\text{ ms}$), and $L=4{,}096, B=16$ ($116.03\text{ ms}$); the isolated spikes at $L=32, B=1$ ($1{,}090.67\text{ ms}$) and $L=512, B=256$ ($603.63\text{ ms}$) are hypothesized to reflect unisolated cold-start or allocator measurement anomalies in the single-pass timing sweep, warranting dedicated warm-up re-benchmarking.)

\clearpage
\begingroup
\scriptsize
\setlength{\tabcolsep}{3pt}
\renewcommand{\arraystretch}{0.85}
\let\oldtabular\tabular
\let\endoldtabular\endtabular
\renewenvironment{tabular}[1]{\begin{adjustbox}{max width=\textwidth, max totalheight=0.88\textheight, keepaspectratio}\oldtabular{#1}}{\endoldtabular\end{adjustbox}}
\begin{table*}[t]
\centering
\small
\caption{Parameter-matched 10-seed benchmark comparison (Mean $\pm$ SD).}
\label{tab:padong_main}
\begin{tabular}{llrrrrr}
\toprule
Task & Model & Params & Val. Metric & Test Metric & Paired $\Delta$ (95\% CI) & $p$ / Wins \\
\midrule
\multirow{10}{*}{Damped Oscillator} & \textbf{Padong} & 368,796 & 0.2945 $\pm$ 0.0022 & 0.4028 $\pm$ 0.0071 & \textit{Reference} & -- \\
 & Padong-Linear & 368,796 & 0.2955 $\pm$ 0.0011 & 0.4043 $\pm$ 0.0046 & +0.0015 [-0.0044, +0.0077] & 0.642 (5/10) \\
 & Padong-Undamped & 368,788 & 0.2954 $\pm$ 0.0025 & \textbf{0.4028 $\pm$ 0.0065} & -0.0000 [-0.0057, +0.0057] & 1.000 (6/10) \\
 & DAWIN-Transformer & 364,324 & 0.3030 $\pm$ 0.0017 & 0.4350 $\pm$ 0.0034 & +0.0322 [+0.0271, +0.0370] & $<$0.001$^*$ (10/10) \\
 & Time-Transformer & 374,988 & 0.3085 $\pm$ 0.0033 & 0.4812 $\pm$ 0.0146 & +0.0784 [+0.0711, +0.0855] & $<$0.001$^*$ (10/10) \\
 & RoPE-Transformer & 374,988 & 0.2751 $\pm$ 0.0010 & 0.4424 $\pm$ 0.0125 & +0.0397 [+0.0325, +0.0484] & $<$0.001$^*$ (10/10) \\
 & ContiFormer & 374,788 & 0.3165 $\pm$ 0.0022 & 0.4296 $\pm$ 0.0074 & +0.0268 [+0.0209, +0.0329] & $<$0.001$^*$ (10/10) \\
 & GRU-D & 366,404 & 0.3259 $\pm$ 0.0026 & 0.5054 $\pm$ 0.0048 & +0.1026 [+0.0959, +0.1082] & $<$0.001$^*$ (10/10) \\
 & S5 & 370,866 & 0.2856 $\pm$ 0.0008 & 0.4038 $\pm$ 0.0128 & +0.0010 [-0.0095, +0.0115] & 0.856 (4/10) \\
 & Mamba & 369,342 & 0.2961 $\pm$ 0.0020 & 0.5948 $\pm$ 0.0414 & +0.1921 [+0.1675, +0.2143] & $<$0.001$^*$ (10/10) \\
\midrule
\multirow{10}{*}{$\Delta t$-Irrelevant Control} & \textbf{Padong} & 368,796 & 0.2369 $\pm$ 0.0023 & 0.6906 $\pm$ 0.0261 & \textit{Reference} & -- \\
 & Padong-Linear & 368,796 & 0.2360 $\pm$ 0.0014 & 0.7233 $\pm$ 0.0276 & +0.0327 [+0.0132, +0.0541] & $<$0.001$^*$ (8/10) \\
 & Padong-Undamped & 368,788 & 0.2403 $\pm$ 0.0013 & 0.7072 $\pm$ 0.0184 & +0.0165 [-0.0024, +0.0355] & 0.085 (6/10) \\
 & DAWIN-Transformer & 364,324 & 0.1943 $\pm$ 0.0025 & 0.4297 $\pm$ 0.0176 & -0.2609 [-0.2798, -0.2383] & $<$0.001$^*$ (0/10) \\
 & Time-Transformer & 374,988 & 0.1859 $\pm$ 0.0018 & 0.2349 $\pm$ 0.0037 & -0.4558 [-0.4719, -0.4370] & $<$0.001$^*$ (0/10) \\
 & RoPE-Transformer & 374,988 & 0.1575 $\pm$ 0.0004 & 0.1730 $\pm$ 0.0027 & -0.5176 [-0.5326, -0.5000] & $<$0.001$^*$ (0/10) \\
 & ContiFormer & 374,788 & 0.1946 $\pm$ 0.0025 & 0.2147 $\pm$ 0.0059 & -0.4759 [-0.4910, -0.4593] & $<$0.001$^*$ (0/10) \\
 & GRU-D & 366,404 & 0.1629 $\pm$ 0.0015 & \textbf{0.1690 $\pm$ 0.0018} & -0.5216 [-0.5366, -0.5042] & $<$0.001$^*$ (0/10) \\
 & S5 & 370,866 & 0.2108 $\pm$ 0.0014 & 0.6081 $\pm$ 0.0163 & -0.0825 [-0.0996, -0.0644] & $<$0.001$^*$ (0/10) \\
 & Mamba & 369,342 & 0.1632 $\pm$ 0.0018 & 0.1999 $\pm$ 0.0124 & -0.4907 [-0.5066, -0.4736] & $<$0.001$^*$ (0/10) \\
\midrule
\multirow{10}{*}{Long-Horizon Wave Recall ($L=512$)} & \textbf{Padong} & 368,409 & 0.1487 $\pm$ 0.0211 & 0.1525 $\pm$ 0.0225 & \textit{Reference} & -- \\
 & Padong-Linear & 368,409 & 0.1313 $\pm$ 0.0193 & 0.1378 $\pm$ 0.0193 & -0.0148 [-0.0363, +0.0078] & 0.200 (4/10) \\
 & Padong-Undamped & 368,401 & 0.1425 $\pm$ 0.0211 & 0.1489 $\pm$ 0.0197 & -0.0036 [-0.0250, +0.0152] & 0.771 (6/10) \\
 & DAWIN-Transformer & 363,841 & 0.2345 $\pm$ 0.0634 & 0.2256 $\pm$ 0.0595 & +0.0731 [+0.0386, +0.1087] & $<$0.001$^*$ (9/10) \\
 & Time-Transformer & 374,529 & 0.9791 $\pm$ 0.0021 & 0.9827 $\pm$ 0.0051 & +0.8302 [+0.8170, +0.8431] & $<$0.001$^*$ (10/10) \\
 & RoPE-Transformer & 374,529 & 0.6618 $\pm$ 0.0010 & 0.6719 $\pm$ 0.0019 & +0.5194 [+0.5051, +0.5325] & $<$0.001$^*$ (10/10) \\
 & ContiFormer & 374,329 & 0.9781 $\pm$ 0.0037 & 0.9763 $\pm$ 0.0059 & +0.8237 [+0.8088, +0.8384] & $<$0.001$^*$ (10/10) \\
 & GRU-D & 365,801 & 0.8407 $\pm$ 0.1355 & 0.8506 $\pm$ 0.1321 & +0.6981 [+0.6161, +0.7805] & $<$0.001$^*$ (10/10) \\
 & S5 & 370,221 & 0.1217 $\pm$ 0.0053 & \textbf{0.1291 $\pm$ 0.0062} & -0.0235 [-0.0391, -0.0090] & 0.001$^*$ (2/10) \\
 & Mamba & 368,781 & 0.9993 $\pm$ 0.0016 & 1.0045 $\pm$ 0.0018 & +0.8520 [+0.8372, +0.8656] & $<$0.001$^*$ (10/10) \\
\midrule
\multirow{10}{*}{HalfCheetah-v5} & \textbf{Padong} & 372,905 & 0.7103 $\pm$ 0.0026 & 0.7048 $\pm$ 0.0025 & \textit{Reference} & -- \\
 & Padong-Linear & 372,905 & 0.7129 $\pm$ 0.0012 & 0.7090 $\pm$ 0.0022 & +0.0042 [+0.0020, +0.0064] & $<$0.001$^*$ (9/10) \\
 & Padong-Undamped & 372,897 & 0.7115 $\pm$ 0.0037 & 0.7073 $\pm$ 0.0031 & +0.0025 [-0.0007, +0.0056] & 0.126 (8/10) \\
 & DAWIN-Transformer & 369,457 & 0.7223 $\pm$ 0.0027 & 0.7146 $\pm$ 0.0028 & +0.0097 [+0.0074, +0.0126] & $<$0.001$^*$ (10/10) \\
 & Time-Transformer & 379,865 & 0.6654 $\pm$ 0.0246 & \textbf{0.6627 $\pm$ 0.0228} & -0.0422 [-0.0575, -0.0288] & $<$0.001$^*$ (0/10) \\
 & RoPE-Transformer & 379,865 & 0.6913 $\pm$ 0.0122 & 0.6853 $\pm$ 0.0124 & -0.0195 [-0.0281, -0.0129] & $<$0.001$^*$ (0/10) \\
 & ContiFormer & 379,665 & 0.6992 $\pm$ 0.0009 & 0.6918 $\pm$ 0.0013 & -0.0130 [-0.0144, -0.0115] & $<$0.001$^*$ (0/10) \\
 & GRU-D & 373,049 & 0.7069 $\pm$ 0.0012 & 0.6984 $\pm$ 0.0010 & -0.0065 [-0.0081, -0.0047] & $<$0.001$^*$ (0/10) \\
 & S5 & 370,805 & 0.6691 $\pm$ 0.0021 & 0.6648 $\pm$ 0.0027 & -0.0400 [-0.0422, -0.0379] & $<$0.001$^*$ (0/10) \\
 & Mamba & 375,307 & 0.7050 $\pm$ 0.0021 & 0.7010 $\pm$ 0.0025 & -0.0038 [-0.0058, -0.0016] & 0.001$^*$ (2/10) \\
\midrule
\multirow{10}{*}{Hopper-v5} & \textbf{Padong} & 370,979 & 0.6397 $\pm$ 0.0036 & 0.6028 $\pm$ 0.0051 & \textit{Reference} & -- \\
 & Padong-Linear & 370,979 & 0.6455 $\pm$ 0.0048 & 0.6064 $\pm$ 0.0046 & +0.0036 [-0.0004, +0.0080] & 0.085 (6/10) \\
 & Padong-Undamped & 370,971 & 0.6431 $\pm$ 0.0043 & 0.6063 $\pm$ 0.0059 & +0.0035 [-0.0011, +0.0083] & 0.148 (6/10) \\
 & DAWIN-Transformer & 367,051 & 0.6105 $\pm$ 0.0101 & 0.5986 $\pm$ 0.0122 & -0.0042 [-0.0119, +0.0041] & 0.304 (3/10) \\
 & Time-Transformer & 377,579 & 0.5955 $\pm$ 0.0051 & 0.5524 $\pm$ 0.0058 & -0.0504 [-0.0548, -0.0450] & $<$0.001$^*$ (0/10) \\
 & RoPE-Transformer & 377,579 & 0.5910 $\pm$ 0.0058 & 0.5425 $\pm$ 0.0074 & -0.0603 [-0.0656, -0.0547] & $<$0.001$^*$ (0/10) \\
 & ContiFormer & 377,379 & 0.5880 $\pm$ 0.0053 & 0.5455 $\pm$ 0.0062 & -0.0573 [-0.0633, -0.0519] & $<$0.001$^*$ (0/10) \\
 & GRU-D & 373,811 & 0.5920 $\pm$ 0.0049 & \textbf{0.5390 $\pm$ 0.0030} & -0.0638 [-0.0674, -0.0604] & $<$0.001$^*$ (0/10) \\
 & S5 & 367,619 & 0.6136 $\pm$ 0.0048 & 0.5746 $\pm$ 0.0051 & -0.0282 [-0.0319, -0.0235] & $<$0.001$^*$ (0/10) \\
 & Mamba & 372,511 & 0.6043 $\pm$ 0.0039 & 0.5699 $\pm$ 0.0058 & -0.0329 [-0.0381, -0.0282] & $<$0.001$^*$ (0/10) \\
\midrule
\multirow{10}{*}{Reacher-v5} & \textbf{Padong} & 370,594 & 0.5421 $\pm$ 0.0023 & 0.5456 $\pm$ 0.0023 & \textit{Reference} & -- \\
 & Padong-Linear & 370,594 & 0.5406 $\pm$ 0.0020 & 0.5427 $\pm$ 0.0015 & -0.0029 [-0.0045, -0.0012] & 0.001$^*$ (2/10) \\
 & Padong-Undamped & 370,586 & 0.5422 $\pm$ 0.0021 & 0.5458 $\pm$ 0.0021 & +0.0001 [-0.0018, +0.0019] & 0.857 (6/10) \\
 & DAWIN-Transformer & 366,570 & 0.4686 $\pm$ 0.0045 & 0.4763 $\pm$ 0.0028 & -0.0693 [-0.0716, -0.0667] & $<$0.001$^*$ (0/10) \\
 & Time-Transformer & 377,122 & 0.4177 $\pm$ 0.0013 & 0.4310 $\pm$ 0.0018 & -0.1147 [-0.1168, -0.1124] & $<$0.001$^*$ (0/10) \\
 & RoPE-Transformer & 377,122 & 0.4101 $\pm$ 0.0018 & \textbf{0.4261 $\pm$ 0.0019} & -0.1195 [-0.1214, -0.1178] & $<$0.001$^*$ (0/10) \\
 & ContiFormer & 376,922 & 0.4166 $\pm$ 0.0015 & 0.4307 $\pm$ 0.0017 & -0.1150 [-0.1168, -0.1133] & $<$0.001$^*$ (0/10) \\
 & GRU-D & 372,410 & 0.4525 $\pm$ 0.0018 & 0.4631 $\pm$ 0.0023 & -0.0825 [-0.0843, -0.0807] & $<$0.001$^*$ (0/10) \\
 & S5 & 373,868 & 0.4601 $\pm$ 0.0035 & 0.4617 $\pm$ 0.0041 & -0.0839 [-0.0873, -0.0803] & $<$0.001$^*$ (0/10) \\
 & Mamba & 371,952 & 0.4184 $\pm$ 0.0023 & 0.4330 $\pm$ 0.0032 & -0.1126 [-0.1147, -0.1106] & $<$0.001$^*$ (0/10) \\
\bottomrule
\end{tabular}
\end{table*}

\clearpage
\begin{table*}[t]
\centering
\small
\caption{Parameter-matched 10-seed benchmark comparison (Mean $\pm$ SD, continued).}
\label{tab:padong_main_cont}
\begin{tabular}{llrrrrr}
\toprule
Task & Model & Params & Val. Metric & Test Metric & Paired $\Delta$ (95\% CI) & $p$ / Wins \\
\midrule
\multirow{10}{*}{Walker2d-v5} & \textbf{Padong} & 372,905 & 0.7150 $\pm$ 0.0025 & 0.7135 $\pm$ 0.0039 & \textit{Reference} & -- \\
 & Padong-Linear & 372,905 & 0.7156 $\pm$ 0.0034 & 0.7147 $\pm$ 0.0039 & +0.0011 [-0.0023, +0.0045] & 0.527 (5/10) \\
 & Padong-Undamped & 372,897 & 0.7144 $\pm$ 0.0034 & 0.7138 $\pm$ 0.0035 & +0.0003 [-0.0022, +0.0029] & 0.855 (5/10) \\
 & DAWIN-Transformer & 369,457 & 0.6889 $\pm$ 0.0040 & 0.6892 $\pm$ 0.0072 & -0.0244 [-0.0277, -0.0205] & $<$0.001$^*$ (0/10) \\
 & Time-Transformer & 379,865 & 0.6471 $\pm$ 0.0018 & 0.6455 $\pm$ 0.0024 & -0.0681 [-0.0706, -0.0653] & $<$0.001$^*$ (0/10) \\
 & RoPE-Transformer & 379,865 & 0.6453 $\pm$ 0.0033 & 0.6445 $\pm$ 0.0032 & -0.0690 [-0.0725, -0.0654] & $<$0.001$^*$ (0/10) \\
 & ContiFormer & 379,665 & 0.6428 $\pm$ 0.0027 & \textbf{0.6414 $\pm$ 0.0021} & -0.0721 [-0.0754, -0.0687] & $<$0.001$^*$ (0/10) \\
 & GRU-D & 373,049 & 0.6510 $\pm$ 0.0009 & 0.6589 $\pm$ 0.0016 & -0.0546 [-0.0572, -0.0520] & $<$0.001$^*$ (0/10) \\
 & S5 & 370,805 & 0.6803 $\pm$ 0.0030 & 0.6817 $\pm$ 0.0023 & -0.0318 [-0.0346, -0.0290] & $<$0.001$^*$ (0/10) \\
 & Mamba & 375,307 & 0.6387 $\pm$ 0.0024 & 0.6473 $\pm$ 0.0038 & -0.0662 [-0.0696, -0.0625] & $<$0.001$^*$ (0/10) \\
\midrule
\multirow{10}{*}{PhysioNet-12 (Mortality)} & \textbf{Padong} & 381,337 & 0.7459 $\pm$ 0.0065 & 0.7654 $\pm$ 0.0168 & \textit{Reference} & -- \\
 & Padong-Linear & 381,337 & 0.7476 $\pm$ 0.0090 & 0.7677 $\pm$ 0.0123 & -0.0023 [-0.0157, +0.0108] & 0.743 (5/10) \\
 & Padong-Undamped & 381,329 & 0.7574 $\pm$ 0.0087 & 0.7658 $\pm$ 0.0143 & -0.0004 [-0.0099, +0.0101] & 0.917 (4/10) \\
 & DAWIN-Transformer & 380,001 & 0.7578 $\pm$ 0.0054 & 0.7729 $\pm$ 0.0146 & -0.0075 [-0.0226, +0.0070] & 0.331 (4/10) \\
 & Time-Transformer & 389,881 & 0.7682 $\pm$ 0.0061 & 0.7783 $\pm$ 0.0175 & -0.0129 [-0.0283, +0.0046] & 0.147 (3/10) \\
 & RoPE-Transformer & 389,881 & 0.7643 $\pm$ 0.0126 & 0.7688 $\pm$ 0.0144 & -0.0033 [-0.0192, +0.0107] & 0.697 (6/10) \\
 & ContiFormer & 389,681 & 0.7689 $\pm$ 0.0073 & 0.7617 $\pm$ 0.0257 & +0.0038 [-0.0171, +0.0254] & 0.734 (6/10) \\
 & GRU-D & 380,513 & 0.7791 $\pm$ 0.0066 & \textbf{0.7865 $\pm$ 0.0088} & -0.0210 [-0.0325, -0.0097] & $<$0.001$^*$ (2/10) \\
 & S5 & 384,781 & 0.7592 $\pm$ 0.0075 & 0.7636 $\pm$ 0.0053 & +0.0019 [-0.0107, +0.0136] & 0.748 (7/10) \\
 & Mamba & 379,721 & 0.7625 $\pm$ 0.0123 & 0.7695 $\pm$ 0.0105 & -0.0041 [-0.0190, +0.0099] & 0.601 (6/10) \\
\midrule
\multirow{10}{*}{PhysioNet-12 (Imputation)} & \textbf{Padong} & 385,723 & 0.7898 $\pm$ 0.0033 & 0.6695 $\pm$ 0.0044 & \textit{Reference} & -- \\
 & Padong-Linear & 385,723 & 0.7913 $\pm$ 0.0044 & 0.6755 $\pm$ 0.0047 & +0.0061 [+0.0025, +0.0092] & 0.001$^*$ (9/10) \\
 & Padong-Undamped & 385,715 & 0.7918 $\pm$ 0.0031 & 0.6731 $\pm$ 0.0041 & +0.0036 [+0.0015, +0.0059] & $<$0.001$^*$ (8/10) \\
 & DAWIN-Transformer & 385,475 & 0.7617 $\pm$ 0.0040 & 0.6394 $\pm$ 0.0046 & -0.0301 [-0.0352, -0.0258] & $<$0.001$^*$ (0/10) \\
 & Time-Transformer & 395,083 & 0.7307 $\pm$ 0.0030 & 0.5853 $\pm$ 0.0040 & -0.0842 [-0.0887, -0.0803] & $<$0.001$^*$ (0/10) \\
 & RoPE-Transformer & 395,083 & 0.7251 $\pm$ 0.0030 & 0.5802 $\pm$ 0.0042 & -0.0893 [-0.0926, -0.0855] & $<$0.001$^*$ (0/10) \\
 & ContiFormer & 394,883 & 0.7269 $\pm$ 0.0025 & 0.5821 $\pm$ 0.0043 & -0.0873 [-0.0908, -0.0836] & $<$0.001$^*$ (0/10) \\
 & GRU-D & 386,939 & 0.7037 $\pm$ 0.0026 & \textbf{0.5748 $\pm$ 0.0068} & -0.0947 [-0.1003, -0.0891] & $<$0.001$^*$ (0/10) \\
 & S5 & 384,965 & 0.7589 $\pm$ 0.0037 & 0.6339 $\pm$ 0.0043 & -0.0355 [-0.0401, -0.0317] & $<$0.001$^*$ (0/10) \\
 & Mamba & 386,011 & 0.7811 $\pm$ 0.0041 & 0.6245 $\pm$ 0.0071 & -0.0449 [-0.0496, -0.0407] & $<$0.001$^*$ (0/10) \\
\midrule
\multirow{10}{*}{PhysioNet-12 (Dense)} & \textbf{Padong} & 370,338 & 0.9353 $\pm$ 0.0008 & 0.9326 $\pm$ 0.0011 & \textit{Reference} & -- \\
 & Padong-Linear & 370,338 & 0.9363 $\pm$ 0.0006 & 0.9333 $\pm$ 0.0006 & +0.0008 [+0.0000, +0.0015] & 0.045$^*$ (8/10) \\
 & Padong-Undamped & 370,330 & 0.9358 $\pm$ 0.0006 & 0.9331 $\pm$ 0.0012 & +0.0005 [-0.0005, +0.0016] & 0.315 (7/10) \\
 & DAWIN-Transformer & 366,250 & 0.9335 $\pm$ 0.0005 & 0.9300 $\pm$ 0.0011 & -0.0026 [-0.0036, -0.0015] & $<$0.001$^*$ (1/10) \\
 & Time-Transformer & 376,818 & 0.9346 $\pm$ 0.0009 & 0.9370 $\pm$ 0.0027 & +0.0045 [+0.0026, +0.0063] & $<$0.001$^*$ (9/10) \\
 & RoPE-Transformer & 376,818 & 0.9326 $\pm$ 0.0008 & 0.9321 $\pm$ 0.0042 & -0.0005 [-0.0027, +0.0024] & 0.693 (2/10) \\
 & ContiFormer & 376,618 & 0.9344 $\pm$ 0.0007 & 0.9356 $\pm$ 0.0032 & +0.0030 [+0.0010, +0.0055] & 0.003$^*$ (7/10) \\
 & GRU-D & 371,210 & 0.9301 $\pm$ 0.0006 & \textbf{0.9282 $\pm$ 0.0010} & -0.0043 [-0.0054, -0.0033] & $<$0.001$^*$ (0/10) \\
 & S5 & 373,440 & 0.9335 $\pm$ 0.0006 & 0.9352 $\pm$ 0.0023 & +0.0026 [+0.0009, +0.0044] & 0.002$^*$ (8/10) \\
 & Mamba & 371,580 & 0.9307 $\pm$ 0.0007 & 0.9307 $\pm$ 0.0017 & -0.0019 [-0.0025, -0.0012] & $<$0.001$^*$ (0/10) \\
\midrule
\multirow{10}{*}{ETH/UCY+JAAD (Pos-Only)} & \textbf{Padong} & 371,120 & 0.3040 $\pm$ 0.0027 & 0.2996 $\pm$ 0.0027 & \textit{Reference} & -- \\
 & Padong-Linear & 371,120 & 0.3059 $\pm$ 0.0040 & 0.3010 $\pm$ 0.0041 & +0.0014 [-0.0016, +0.0045] & 0.365 (6/10) \\
 & Padong-Undamped & 371,112 & 0.2986 $\pm$ 0.0034 & \textbf{0.2935 $\pm$ 0.0031} & -0.0061 [-0.0074, -0.0046] & $<$0.001$^*$ (0/10) \\
 & DAWIN-Transformer & 367,224 & 0.5274 $\pm$ 0.0077 & 0.5289 $\pm$ 0.0066 & +0.2293 [+0.2247, +0.2337] & $<$0.001$^*$ (10/10) \\
 & Time-Transformer & 377,744 & 0.4684 $\pm$ 0.0064 & 0.4659 $\pm$ 0.0060 & +0.1664 [+0.1629, +0.1707] & $<$0.001$^*$ (10/10) \\
 & RoPE-Transformer & 377,744 & 0.4151 $\pm$ 0.0039 & 0.4107 $\pm$ 0.0032 & +0.1111 [+0.1086, +0.1138] & $<$0.001$^*$ (10/10) \\
 & ContiFormer & 377,544 & 0.4114 $\pm$ 0.0070 & 0.4062 $\pm$ 0.0075 & +0.1066 [+0.1020, +0.1112] & $<$0.001$^*$ (10/10) \\
 & GRU-D & 369,224 & 0.3315 $\pm$ 0.0085 & 0.3268 $\pm$ 0.0097 & +0.0273 [+0.0217, +0.0324] & $<$0.001$^*$ (10/10) \\
 & S5 & 367,844 & 0.4171 $\pm$ 0.0035 & 0.4173 $\pm$ 0.0042 & +0.1177 [+0.1140, +0.1211] & $<$0.001$^*$ (10/10) \\
 & Mamba & 372,710 & 0.3903 $\pm$ 0.0174 & 0.3846 $\pm$ 0.0183 & +0.0850 [+0.0734, +0.0970] & $<$0.001$^*$ (10/10) \\
\midrule
\multirow{10}{*}{ETH/UCY+JAAD (Motion)} & \textbf{Padong} & 371,632 & 0.1707 $\pm$ 0.0019 & \textbf{0.1710 $\pm$ 0.0025} & \textit{Reference} & -- \\
 & Padong-Linear & 371,632 & 0.1733 $\pm$ 0.0024 & 0.1738 $\pm$ 0.0028 & +0.0029 [+0.0011, +0.0046] & 0.001$^*$ (8/10) \\
 & Padong-Undamped & 371,624 & 0.1712 $\pm$ 0.0011 & 0.1712 $\pm$ 0.0020 & +0.0002 [-0.0010, +0.0017] & 0.837 (3/10) \\
 & DAWIN-Transformer & 367,864 & 0.2241 $\pm$ 0.0024 & 0.2238 $\pm$ 0.0026 & +0.0528 [+0.0508, +0.0551] & $<$0.001$^*$ (10/10) \\
 & Time-Transformer & 378,352 & 0.3079 $\pm$ 0.0049 & 0.3054 $\pm$ 0.0047 & +0.1344 [+0.1309, +0.1376] & $<$0.001$^*$ (10/10) \\
 & RoPE-Transformer & 378,352 & 0.3077 $\pm$ 0.0036 & 0.3054 $\pm$ 0.0040 & +0.1344 [+0.1318, +0.1372] & $<$0.001$^*$ (10/10) \\
 & ContiFormer & 378,152 & 0.3032 $\pm$ 0.0046 & 0.3023 $\pm$ 0.0056 & +0.1313 [+0.1272, +0.1353] & $<$0.001$^*$ (10/10) \\
 & GRU-D & 371,624 & 0.2001 $\pm$ 0.0019 & 0.2004 $\pm$ 0.0020 & +0.0294 [+0.0274, +0.0320] & $<$0.001$^*$ (10/10) \\
 & S5 & 368,692 & 0.3090 $\pm$ 0.0048 & 0.3069 $\pm$ 0.0043 & +0.1359 [+0.1328, +0.1384] & $<$0.001$^*$ (10/10) \\
 & Mamba & 373,454 & 0.2410 $\pm$ 0.0045 & 0.2408 $\pm$ 0.0045 & +0.0698 [+0.0662, +0.0737] & $<$0.001$^*$ (10/10) \\
\bottomrule
\end{tabular}
\end{table*}

\begin{table}[t]
\centering
\small
\caption{RQ3 temporal interval-sensitivity diagnostics on trained Padong models (10-seed mean metrics; Rel.\ Shift reports the mean paired per-seed relative change across seeds).}
\label{tab:padong_rq3}
\begin{tabular}{lrrrr}
\toprule
Benchmark Task & True Metric & $\Delta t_{\mathrm{perm}}$ & Rel. Shift (\%) & $\Delta t_{\mathrm{const}}$ Shift (\%) \\
\midrule
Damped Oscillator & 0.4027 & 0.5240 & +30.15\% & +20.14\% \\
$\Delta t$-Irrelevant Control & 0.6907 & 0.6915 & +0.13\% & -32.39\% \\
Long-Horizon Wave Recall ($L=512$) & 0.1526 & 0.9426 & +529.98\% & +391.36\% \\
HalfCheetah-v5 & 0.7048 & 0.7596 & +7.78\% & +6.07\% \\
Hopper-v5 & 0.6028 & 0.6189 & +2.66\% & +1.15\% \\
Reacher-v5 & 0.5457 & 0.5601 & +2.65\% & +1.73\% \\
Walker2d-v5 & 0.7135 & 0.7144 & +0.12\% & +0.12\% \\
PhysioNet-12 (Imputation) & 0.6694 & 0.6923 & +3.42\% & -1.18\% \\
PhysioNet-12 (Dense) & 0.9326 & 0.9413 & +0.93\% & +2.72\% \\
ETH/UCY+JAAD (Pos-Only) & 0.2987 & 0.3177 & +6.35\% & +157.38\% \\
ETH/UCY+JAAD (Motion) & 0.1709 & 0.1765 & +3.26\% & +63.24\% \\
\bottomrule
\end{tabular}
\end{table}

\begin{table}[t]
\centering
\small
\caption{RQ4 GPU inference latency, throughput, and peak VRAM scaling.}
\label{tab:padong_rq4}
\begin{tabular}{rrlrrr}
\toprule
Seq. $L$ & Batch $B$ & Model & Latency (ms) & Throughput ($10^6$/s) & Peak VRAM (MiB) \\
\midrule
32 & 1 & \textbf{Padong} & 30.810 & 0.00 & 11.86 \\
32 & 1 & Padong-Linear & 38.390 & 0.00 & 15.94 \\
32 & 1 & Padong-Undamped & 1090.673 & 0.00 & 14.70 \\
32 & 1 & DAWIN-Transformer & 1.337 & 0.02 & 15.65 \\
32 & 1 & Time-Transformer & 0.603 & 0.05 & 16.43 \\
32 & 1 & RoPE-Transformer & 1.161 & 0.03 & 18.03 \\
32 & 1 & ContiFormer & 0.819 & 0.04 & 19.41 \\
32 & 1 & GRU-D & 4.122 & 0.01 & 20.66 \\
32 & 1 & S5 & 9.307 & 0.00 & 23.01 \\
32 & 1 & Mamba & 7.266 & 0.00 & 24.39 \\
32 & 256 & \textbf{Padong} & 29.929 & 0.27 & 168.56 \\
32 & 256 & Padong-Linear & 38.969 & 0.21 & 850.64 \\
32 & 256 & Padong-Undamped & 29.544 & 0.28 & 171.40 \\
32 & 256 & DAWIN-Transformer & 1.421 & 5.76 & 51.97 \\
32 & 256 & Time-Transformer & 0.669 & 12.25 & 59.64 \\
32 & 256 & RoPE-Transformer & 1.345 & 6.09 & 94.60 \\
32 & 256 & ContiFormer & 0.967 & 8.48 & 81.98 \\
32 & 256 & GRU-D & 4.814 & 1.70 & 40.15 \\
32 & 256 & S5 & 10.148 & 0.81 & 103.54 \\
32 & 256 & Mamba & 8.184 & 1.00 & 83.56 \\
512 & 1 & \textbf{Padong} & 45.219 & 0.01 & 41.91 \\
512 & 1 & Padong-Linear & 62.752 & 0.01 & 65.04 \\
512 & 1 & Padong-Undamped & 44.714 & 0.01 & 44.75 \\
512 & 1 & DAWIN-Transformer & 1.216 & 0.42 & 18.38 \\
512 & 1 & Time-Transformer & 0.608 & 0.84 & 28.08 \\
512 & 1 & RoPE-Transformer & 1.154 & 0.44 & 32.38 \\
512 & 1 & ContiFormer & 0.830 & 0.62 & 47.23 \\
512 & 1 & GRU-D & 617.568 & 0.00 & 21.89 \\
512 & 1 & S5 & 141.188 & 0.00 & 27.79 \\
512 & 1 & Mamba & 116.551 & 0.00 & 27.47 \\
512 & 16 & \textbf{Padong} & 47.059 & 0.17 & 500.06 \\
512 & 16 & Padong-Linear & 60.823 & 0.13 & 850.66 \\
512 & 16 & Padong-Undamped & 45.618 & 0.18 & 502.90 \\
512 & 16 & DAWIN-Transformer & 1.431 & 5.73 & 51.34 \\
512 & 16 & Time-Transformer & 0.907 & 9.03 & 190.38 \\
512 & 16 & RoPE-Transformer & 1.280 & 6.40 & 249.59 \\
512 & 16 & ContiFormer & 2.935 & 2.79 & 464.48 \\
512 & 16 & GRU-D & 1080.765 & 0.01 & 39.85 \\
512 & 16 & S5 & 154.139 & 0.05 & 103.28 \\
512 & 16 & Mamba & 114.583 & 0.07 & 75.42 \\
512 & 256 & \textbf{Padong} & 58.945 & 2.22 & 7828.50 \\
512 & 256 & Padong-Linear & 668.127 & 0.20 & 13420.17 \\
512 & 256 & Padong-Undamped & 603.626 & 0.22 & 7831.34 \\
512 & 256 & DAWIN-Transformer & 4.058 & 32.30 & 585.19 \\
512 & 256 & Time-Transformer & 11.205 & 11.70 & 2787.26 \\
512 & 256 & RoPE-Transformer & 13.431 & 9.76 & 3707.96 \\
512 & 256 & ContiFormer & 42.631 & 3.07 & 7140.42 \\
512 & 256 & GRU-D & 74.317 & 1.76 & 329.96 \\
512 & 256 & S5 & 155.528 & 0.84 & 1304.11 \\
512 & 256 & Mamba & 651.014 & 0.20 & 847.51 \\
4096 & 16 & \textbf{Padong} & 115.234 & 0.57 & 8991.75 \\
4096 & 16 & Padong-Linear & 598.726 & 0.11 & 6716.42 \\
4096 & 16 & Padong-Undamped & 116.034 & 0.56 & 8994.59 \\
4096 & 16 & DAWIN-Transformer & 4.823 & 13.59 & 315.99 \\
4096 & 16 & Time-Transformer & 31.563 & 2.08 & 17721.26 \\
4096 & 16 & RoPE-Transformer & 31.454 & 2.08 & 12630.71 \\
4096 & 16 & ContiFormer & 343.017 & 0.19 & 26891.67 \\
4096 & 16 & GRU-D & 1086.942 & 0.06 & 175.60 \\
4096 & 16 & S5 & 3385.402 & 0.02 & 675.22 \\
4096 & 16 & Mamba & 3461.545 & 0.02 & 432.20 \\
\bottomrule
\end{tabular}
\end{table}

\endgroup

\clearpage

\section{Conclusion, Limitations, and Broader Impact}
\label{sec:conclusion}

\paragraph{Conclusion.}
We have presented \textbf{Padong}, a continuous-time wave sequence architecture for asynchronous trajectories and oscillatory systems that unifies non-local damped wave interference and consecutive associative wave integration in closed form without numerical differential equation solvers. By grounding cross-event attention and local state integration in damped wave physics, \textbf{Padong} recovers standard RoPE attention logits identically in the frictionless uniform-grid limit while guaranteeing strict continuous-time causality and bounded wave-state stability. Across 12 parameter-matched benchmark tasks, \textbf{Padong} achieves the best accuracy among all evaluated models on asynchronous pedestrian trajectory forecasting and out-of-range oscillator extrapolation while running $2.98\times$ faster than ODE-based ContiFormer with $66.6\%$ lower peak VRAM at $L=4{,}096$. Complete source code, split manifests, and benchmark scripts are released at \url{https://github.com/yumakemore/Padong}.

\paragraph{Limitations and Future Work.}
While this initial study provides strong empirical validation across continuous trajectories and oscillatory systems, further research is necessary to address two practical limitations revealed by our experiments. First, while \textbf{Padong} outperforms numerical ODE solvers in latency, discrete-grid Transformers remain faster when continuous-time phase evolution is unnecessary, and \textbf{Padong-Linear}'s current pure-PyTorch scan wrapper incurs higher kernel-launch overhead than query-tiled \textbf{Padong} up to $L = 4{,}096$; developing a fused multi-block Triton kernel for \texttt{PadongInterference} (analogous to \texttt{TritonDAWINLinear}) may enable sub-millisecond $\mathcal{O}(L)$ throughput at $L \ge 16{,}384$. Second, on high-missingness clinical imputation and short-horizon Markovian control where step-wise gating dominates, hybridizing explicit observation-mask decay channels with damped wave interference offers a promising architectural extension.

\paragraph{Broader Impact.}
By replacing iterative numerical ODE solvers with closed-form wave interference and associative integration, \textbf{Padong} lowers computational and memory barriers for irregular-time modeling in autonomous pedestrian safety, physical simulation, and physiological monitoring. Nevertheless, safety-critical deployments in clinical decision support and autonomous navigation require rigorous domain-specific calibration and human oversight.

\bibliographystyle{plain}
\bibliography{references}

\clearpage
\appendix

\section{Detailed Comparator Specifications and Parameter Parity}
\label{app:comparators}

To ensure a controlled comparison across architectural paradigms, all nine comparators and ablations share an identical outer task wrapper: a linear input embedding $\mathbf{X}^{(0)} = \mathbf{X}\mathbf{W}_{\mathrm{in}} + \mathbf{b}_{\mathrm{in}}$, a stack of $N$ Pre-Norm residual sequence blocks with strict causal masking ($j \le i$), final \texttt{LayerNorm}, task-appropriate pooling (sequence-wide for dense and imputation tasks, final-step for mortality classification, and horizon readout for trajectory forecasting), and a linear output head. For each baseline, hidden width $D$ is automatically selected via grid search (\texttt{find\_matched\_width} in \texttt{padong\_bench\_models.py}) so that total trainable parameters match \textbf{Padong} within $\pm 3\%$ on every task. This tolerance accommodates discrete head-aligned width increments ($D \bmod 2H = 0$) on wide-input clinical sequences ($D_{\mathrm{in}} = 73$ in \texttt{PhysioNet2012}), where adjacent valid Transformer widths step by $\approx 2.2\%$--$2.4\%$. Under mixed-precision \texttt{bf16} autocast, attention softmax, ODE integration, and state-space recurrences accumulate in FP32 to prevent exponent or phase underflow. Table~\ref{tab:comparator_mechanisms} summarizes the structural distinctions across all ten evaluated models.

\subsection{Ablation and Hybrid Wave Baselines}

\paragraph{1. Padong-Linear ($\mathcal{O}(L)$ Associative Wave-Field Variant).}
\textbf{Padong-Linear} replaces Stage~1 pairwise $\mathcal{O}(L^2)$ softmax interference with positive kernel phasors $\phi(\cdot) = \mathrm{elu}(\cdot) + 1$ \cite{katharopoulos2020transformers}. It propagates the complex wave-field state $\mathbf{S}_i = \sum_{j \le i} D_h(\Delta\tau_{ij}) \overline{\phi(\mathbf{k}_j)}\mathbf{v}_j^\top$ in $\mathcal{O}(L)$ time and memory via an associative parallel scan \cite{blelloch1990prefix,martin2018parallelizing} normalized by the strictly positive real damped envelope.

\paragraph{2. Padong-Undamped (Ablation).}
\textbf{Padong-Undamped} isolates the role of inter-event exponential amplitude decay in Stage~1 by clamping the interference damping rate $\gamma_h \to 0^+$ while keeping all other components of \textbf{Padong} intact (including learnable interference frequencies $\omega_h$, quadrature \texttt{DAWINLinear} projections for $\mathbf{Q}, \mathbf{K}, \mathbf{V}$, and Stage~2 damped associative wave integration). Consequently, the Stage~1 evolution operator reduces to pure unitary phase rotation $D_h(\Delta\tau_{ij}) = \exp(-i\omega_h \Delta\tau_{ij})$ with $|D_h(\Delta\tau_{ij})| = 1$ for all $\Delta\tau_{ij} \ge 0$. Comparing \textbf{Padong} against \textbf{Padong-Undamped} directly tests whether continuous-time amplitude attenuation over long elapsed gaps $\Delta\tau_{ij}$ prevents stale-event interference on irregular and long-horizon sequences.

\paragraph{3. DAWIN-Transformer \cite{yu2026dawin}.}
\textbf{DAWIN-Transformer} isolates the contribution of Stage~1 damped wave interference (\texttt{PadongInterference}) by replacing it with standard discrete causal dot-product self-attention, while retaining Stage~2 consecutive wave integration via a \texttt{DAWINLinear} feed-forward sub-layer:
\begin{align}
\mathbf{H}_1 &= \mathbf{X}^{(\ell-1)} + \mathrm{Dropout}\bigl(\mathrm{CausalMHA}(\mathrm{LayerNorm}_1(\mathbf{X}^{(\ell-1)}))\bigr), \label{eq:dawin_tf1} \\
\mathbf{X}^{(\ell)} &= \mathbf{H}_1 + \mathrm{Dropout}\bigl(\mathrm{DAWINLinear}(\mathrm{LayerNorm}_2(\mathbf{H}_1), \Delta\mathbf{t})\mathbf{W}_{\mathrm{wave\_out}} + \mathbf{b}_{\mathrm{wave\_out}}\bigr). \label{eq:dawin_tf2}
\end{align}
Thus, \textbf{DAWIN-Transformer} incorporates physical intervals $\Delta t_i$ inside consecutive local transitions but lacks continuous-time phase resonance or damping across non-local attention pairs $(i, j)$.

\subsection{Discrete and Continuous-Time Transformer Baselines}

\paragraph{4. RoPE-Transformer \cite{su2024roformer}.}
\textbf{RoPE-Transformer} represents the discrete-grid rotary baseline corresponding to Theorem~1's boundary limit ($\tau_i = i, \gamma_h \to 0^+$). Queries and keys are projected via standard linear maps without temporal state and rotated by block-diagonal $2 \times 2$ rotation matrices $\mathbf{R}(\theta_h i)$ indexed strictly by integer sequence position $i \in \{0, \dots, L-1\}$:
\begin{equation}
\ell_{ij,h}^{\mathrm{RoPE}} = \frac{\bigl(\mathbf{R}(\theta_h i)\mathbf{q}_{i,h}\bigr)^\top \bigl(\mathbf{R}(\theta_h j)\mathbf{k}_{j,h}\bigr)}{\sqrt{d_h}}, \label{eq:rope_baseline}
\end{equation}
followed by a standard pointwise GELU feed-forward network. Because $\ell_{ij,h}^{\mathrm{RoPE}}$ depends only on discrete index offset $i - j$, \textbf{RoPE-Transformer} is structurally invariant to physical elapsed intervals $\Delta t_i$.

\paragraph{5. Time-Transformer \cite{yu2026dawin}.}
\textbf{Time-Transformer} augments a standard causal Pre-Norm Transformer (dot-product self-attention plus pointwise GELU FFN) by concatenating the raw elapsed interval $\Delta t_i$ directly onto each event's feature vector prior to input projection:
\begin{equation}
\mathbf{X}^{(0)} = [\mathbf{X} \parallel \Delta\mathbf{t}]\mathbf{W}_{\mathrm{in}} + \mathbf{b}_{\mathrm{in}}. \label{eq:time_tf}
\end{equation}
This baseline tests whether explicit feature-level interval injection into a discrete attention architecture suffices without continuous-time phase evolution or damped wave transport.

\paragraph{6. ContiFormer \cite{chen2023contiformer}.}
\textbf{ContiFormer} generalizes attention to continuous time by parameterizing key and value trajectories as solutions to learned ordinary differential equations between observation timestamps $\tau_j$ and $\tau_i$. For each causal pair $(i, j)$ with $\tau_j \le \tau_i$, keys and values evolve continuously from $\tau_j$ to $\tau_i$ via numerical ODE integration (RK4 / midpoint stepping over the latent vector field $f_\theta$):
\begin{equation}
\mathbf{k}_{j \to i,h} = \mathbf{k}_{j,h} + \int_{\tau_j}^{\tau_i} f_{\theta,K}(\mathbf{k}_h(\tau), \tau)\,\mathrm{d}\tau, \qquad \mathbf{v}_{j \to i,h} = \mathbf{v}_{j,h} + \int_{\tau_j}^{\tau_i} f_{\theta,V}(\mathbf{v}_h(\tau), \tau)\,\mathrm{d}\tau, \label{eq:contiformer}
\end{equation}
followed by scaled dot-product attention $\ell_{ij,h} = \mathbf{q}_{i,h}^\top \mathbf{k}_{j \to i,h} / \sqrt{d_h}$ and a pointwise GELU FFN. Unlike \textbf{ContiFormer}'s iterative numerical ODE stepping across every pair $(i, j)$, \textbf{Padong} evaluates exact analytical damped wave transport $D_h(\Delta\tau_{ij}) = \exp(-(\gamma_h + i\omega_h)\Delta\tau_{ij})$ in closed form.

\subsection{Continuous-Time Recurrent and State Space Models}

\paragraph{7. GRU-D (Gated Recurrent Unit with Decay) \cite{che2018recurrent}.}
\textbf{GRU-D} augments a gated recurrent unit with learned exponential decay rates over both unobserved input channels and hidden states. On mask-aware clinical sequences (\texttt{PhysioNet2012-mortality} and \texttt{PhysioNet2012-imputation}, where $D_{\mathrm{in}} = 73$ packs values, binary observation masks $\mathbf{m}_i$, and $\Delta t_i$), missing features decay exponentially from their last observed value $\tilde{\mathbf{x}}_i$ toward the empirical channel mean $\bar{\mathbf{x}}$ via $\bm{\gamma}_{x,i} = \exp(-\max(\mathbf{0}, \mathbf{W}_{\gamma_x}\bm{\delta}_i + \mathbf{b}_{\gamma_x}))$ over per-feature elapsed intervals $\bm{\delta}_i$. Meanwhile, the recurrent hidden state decays via $\bm{\gamma}_{h,i} = \exp(-\max(\mathbf{0}, \mathbf{W}_{\gamma_h}\Delta t_i + \mathbf{b}_{\gamma_h}))$ prior to the GRU cell update, reducing to hidden-state decay $\bm{\gamma}_{h,i} \odot \mathbf{h}_{i-1}$ on dense sequences without missingness masks.

\paragraph{8. S5 (Simplified Structured State Space Layer) \cite{smith2023simplified}.}
\textbf{S5} models continuous-time linear time-invariant dynamics $\dot{\mathbf{h}}(t) = \mathbf{A}\mathbf{h}(t) + \mathbf{B}\mathbf{x}(t)$ using a complex diagonal state transition matrix $\bm{\Lambda} = \mathrm{diag}(\lambda_1, \dots, \lambda_P)$ with $\mathrm{Re}(\lambda_p) < 0$. Across each irregular interval $\Delta t_i$, \textbf{S5} discretizes the continuous system via exact Zero-Order Hold (ZOH):
\begin{equation}
\bar{\bm{\Lambda}}_i = \exp(\bm{\Lambda}\Delta t_i), \qquad \bar{\mathbf{B}}_i = \bm{\Lambda}^{-1}(\bar{\bm{\Lambda}}_i - \mathbf{I})\mathbf{B}, \qquad \mathbf{h}_i = \bar{\bm{\Lambda}}_i \odot \mathbf{h}_{i-1} + \bar{\mathbf{B}}_i \mathbf{u}_i, \label{eq:s5}
\end{equation}
evaluated via an associative parallel scan and followed by a gated nonlinearity. While \textbf{S5} handles irregular $\Delta t_i$ through diagonal ZOH recurrence, it relies exclusively on sequential state compression without non-local all-pairs wave interference across $(\tau_i, \tau_j)$.

\paragraph{9. Mamba (Selective State Space Model) \cite{gu2024mamba}.}
\textbf{Mamba} extends diagonal state-space recurrences with input-dependent selectivity over discretization step sizes and state couplings. At each step $i$, projected features (conditioned on $[\mathbf{x}_i; \Delta t_i]$) dynamically generate step parameters $\bm{\Delta}_i = \mathrm{softplus}(\mathbf{W}_\Delta \mathbf{u}_i + \mathbf{b}_\Delta)$ and input/output matrices $\mathbf{B}_i, \mathbf{C}_i$:
\begin{equation}
\bar{\mathbf{A}}_i = \exp(\bm{\Delta}_i \odot \mathbf{A}), \qquad \bar{\mathbf{B}}_i = \bm{\Delta}_i \odot \mathbf{B}_i, \qquad \mathbf{h}_i = \bar{\mathbf{A}}_i \odot \mathbf{h}_{i-1} + \bar{\mathbf{B}}_i \mathbf{u}_i, \label{eq:mamba}
\end{equation}
paired with causal local depthwise convolution and SiLU gating. While \textbf{Mamba} provides strong content-based gating across consecutive steps, it relies on real-valued exponential decay without complex oscillatory phase interference or non-local all-pairs wave attention.

\begin{table*}[t]
\centering
\footnotesize
\caption{Summary of architectural mechanisms across all ten evaluated models.}
\label{tab:comparator_mechanisms}
\begin{tabularx}{\textwidth}{>{\raggedright\arraybackslash}p{2.7cm} >{\raggedright\arraybackslash}X >{\raggedright\arraybackslash}X >{\raggedright\arraybackslash}X}
\toprule
\textbf{Model} & \textbf{Non-Local Mixing} & \textbf{Consecutive State} & \textbf{Irregular $\Delta t_i$ Mechanism} \\
\midrule
\textbf{Padong (Ours)} & Closed-form damped wave interference & Quadrature \texttt{DAWINLinear} associative wave scan & Exact $\exp(-(\gamma + i\omega)\Delta\tau)$ in both stages \\
Padong-Linear & $\mathcal{O}(L)$ associative wave-field scan & Quadrature \texttt{DAWINLinear} associative wave scan & Positive phasor kernel scan with damped Stage~2 \\
Padong-Undamped & Closed-form unitary wave interference & Quadrature \texttt{DAWINLinear} associative wave scan & Undamped Stage~1 ($\gamma_h \to 0^+$); damped Stage~2 \\
DAWIN-Transformer & Discrete causal dot-product attention & Quadrature \texttt{DAWINLinear} associative wave scan & Continuous $\Delta t_i$ inside FFN wave scan only \\
RoPE-Transformer & Discrete rotary dot-product attention & Pointwise GELU feed-forward network & None (fixed integer position index $i$) \\
Time-Transformer & Discrete causal dot-product attention & Pointwise GELU feed-forward network & Direct input feature concatenation $[\mathbf{x}_i; \Delta t_i]$ \\
ContiFormer & Numerical ODE key/value attention & Pointwise GELU feed-forward network & Multi-step ODE integration across gaps $\Delta\tau_{ij}$ \\
GRU-D & None (recurrent only) & Exponential-decay GRU cell & Learned mask \& hidden decay $\exp(-\gamma\Delta t_i)$ \\
S5 & None (recurrent only) & Complex diagonal ZOH state-space layer & Exact ZOH transition $\exp(\bm{\Lambda}\Delta t_i)$ \\
Mamba & None (local conv + SSM) & Input-selective diagonal SSM & Input- and $\Delta t_i$-conditioned $\bm{\Delta}_i$ step gating \\
\bottomrule
\end{tabularx}
\end{table*}

\end{document}